\documentclass[letterpaper]{article}
\usepackage{aaai2027}
\usepackage[hyphens]{url}
\usepackage{graphicx}
\usepackage{natbib}
\usepackage{caption}
\usepackage{amsmath}
\usepackage{amssymb}
\usepackage{array}
\usepackage{booktabs}
\usepackage{makecell}
\usepackage{multirow}
\usepackage{placeins}

\newcommand{\methodref}[2]{{\small #1[#2]}}

\title{StreamViT-Prune: Causal Token Reduction Inside Vision Transformers for Efficient Streaming Video-LLMs}
\author{
    Jialong Xue\equalcontrib,
    Junhao Du\equalcontrib,
    Xuan Huang,
    Guo Lu\corresponding
}
\affiliations{
    Shanghai Jiao Tong University\\
    \{mengdeerer, junhao\_du, huang.xuan, luguo2014\}@sjtu.edu.cn
}

\copyrighttext{Preprint. Accepted to the AAAI Conference on Artificial Intelligence (AAAI 2027).}
\newcommand{\methodname}{SVP}

\begin{document}

\maketitle

\begin{abstract}
Streaming video large language models (Video-LLMs) encode every arriving frame through all ViT layers, making visual encoding a bottleneck in online inference.
Recent methods reduce this cost inside the ViT by reusing features from earlier frames, but a reused feature may no longer match the current frame.
We introduce StreamViT-Prune (SVP), a training-free framework that performs causal token pruning inside the ViT.
Since visual information from previous frames is already maintained in the streaming context, only tokens that are important within the current frame or novel relative to recent frames require further encoding.
At selected ViT layers, SVP therefore scores tokens by attention importance and temporal novelty, retaining the top-scoring ones and progressively shortening the sequence processed by later layers. After the multimodal projector, spatial-aware weighted pooling reduces the retained candidates to the final LLM token budget while preserving spatial coverage.
Across five benchmarks and two Video-LLM backbones, SVP achieves state-of-the-art average accuracy among training-free token compression methods at every tested budget.
At a 10\% token budget on LLaVA-OneVision-7B, it reduces visual GFLOPs by 23.5\% and ViT encoding latency by 18.4\%.
\end{abstract}

\section{Introduction}
Video large language models (Video-LLMs) have demonstrated increasingly strong video understanding capabilities by connecting visual encoders with large language models~\cite{liu2023llava,li2024llava,bai2025qwen3vl}.
Streaming Video-LLMs extend this paradigm online, answering queries using only the video observed so far~\cite{chen2024videollmonline,liu2025streamchat,qian2025dispider,di2025rekv,ning2025livevlm,zeng2025streamforest,xu2025streamingvlm}.
In this online setting, a Vision Transformer (ViT) converts each incoming frame into a sequence of patch tokens and processes the full sequence through every encoder layer~\cite{dosovitskiy2021vit}.
Because this computation is repeated for every frame, visual encoding accounts for a substantial share of the cost of streaming inference~\cite{wang2026earlytom,wang2025stc}.
Much of this cost, however, is spent on redundant content, as streaming videos exhibit both spatial and temporal redundancy, with many patches within a frame carrying limited semantic information and adjacent frames often looking similar~\cite{yao2025timechatonline}.
Processing every patch token through the full ViT is therefore unnecessary, and shortening the sequence inside the encoder lowers per-frame encoding cost.
\begin{figure}[!t]
\centering
\includegraphics[width=\columnwidth]{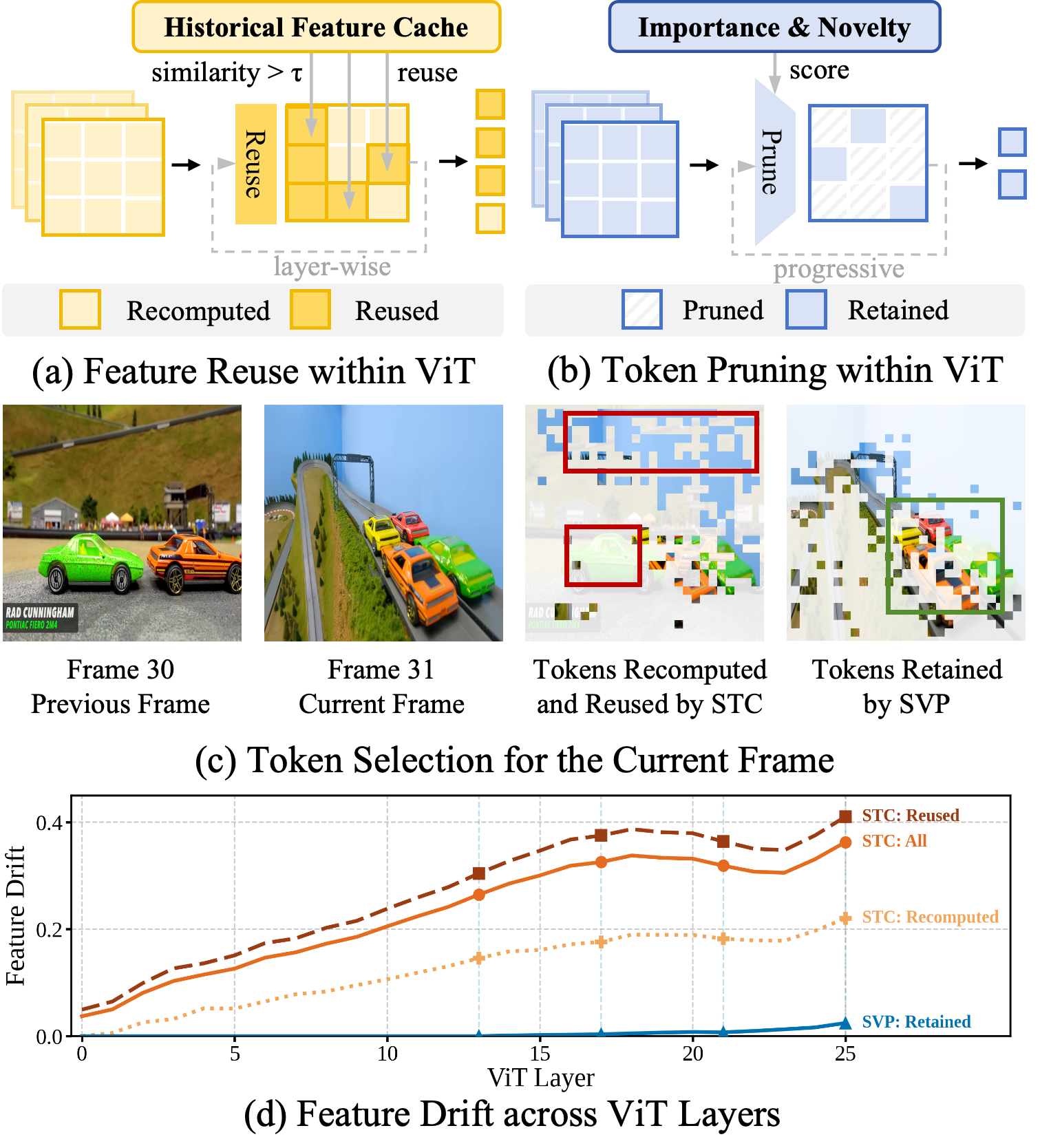}
\caption{
Comparison of STC feature reuse and SVP token pruning.
(a, b) STC reuses cached features for temporally similar patches, whereas SVP progressively prunes low-scoring tokens within the ViT.
(c) STC recomputes a redundant region (upper red box) but reuses stale features in a changed region (lower red box); SVP retains informative current-frame tokens (green box).
(d) Drift from full current-frame encoding, measured as one minus cosine similarity; lower values indicate less drift, and blue dashed lines mark pruning layers.
}
\label{fig:first_image}
\end{figure}

Many existing video token compression methods are designed for offline inference, buffering multiple frames and jointly compressing their encoded visual tokens~\cite{liu2025vidcom2,yuan2025unicomp}. However, such post-encoder compression leaves the visual encoding cost unchanged.

For streaming inference, StreamingAssistant prunes redundant encoded tokens and FluxMem consolidates them in hierarchical memory, reducing the LLM context but not per-frame ViT computation~\cite{jin2025streamingassistant,xie2026fluxmem}.
STC instead accelerates the ViT by reusing cached features for temporally similar patches and recomputing the rest~\cite{wang2025stc}.
Such resemblance, however, does not guarantee that a cached feature still represents the current content.
As shown in Figure~\ref{fig:first_image}, STC may miss changed visual content.
The resulting discrepancy grows across later ViT layers and remains visible even where STC recomputes.
Yet the streaming context already carries the visual information of past frames, so not every patch of the current frame needs to pass through all ViT layers.
Further encoding is only necessary for tokens that are important within the current frame or novel relative to recent frames, and the remaining tokens can be dropped directly.
Features retained in this way stay close to full current-frame encoding, as shown in Figure~\ref{fig:first_image}.

We introduce StreamViT-Prune (SVP), a training-free framework that progressively prunes current-frame tokens inside the ViT.
At selected layers, SVP measures the attention each active token receives within the current frame and how far its features deviate from those retained over recent frames.
Only the highest-scoring tokens continue into subsequent layers, so later layers process progressively shorter sequences.
Directly pruning to the target LLM token budget inside the ViT can discard useful visual evidence before projection, particularly under tight budgets. SVP instead retains a larger candidate set through the remaining ViT layers and applies spatial-aware weighted pooling after the multimodal projector, letting more visual evidence contribute to the target token budget while preserving spatial coverage.

In summary, our main contributions are as follows.
\begin{itemize}
\item We introduce SVP, a training-free framework that progressively selects current-frame tokens for further ViT encoding using attention importance and temporal novelty measured against causally observed frames, rather than reusing historical features.

\item Extensive experiments on five benchmarks and two Video-LLM backbones show that SVP achieves state-of-the-art average accuracy among training-free token compression methods at every tested token budget while improving efficiency. On LLaVA-OneVision-7B, it reduces ViT encoding latency by 18.4\% at a 10\% budget.
\end{itemize}

\section{Related Work}
\label{sec:relatedwork}

\noindent\textbf{Video-LLMs and Streaming Video Models.}~Multimodal large language models (MLLMs) connect visual encoders with large language models for general vision-language understanding~\cite{liu2023llava}. Video-capable MLLMs such as LLaVA-OneVision and Qwen3-VL extend this architecture to video understanding and question answering~\cite{li2024llava,bai2025qwen3vl}. A typical Video-LLM extracts frame- or clip-level features, maps them into the language embedding space through a projector, and feeds the resulting visual tokens into the LLM. Streaming settings introduce additional challenges because frames arrive causally, visual context grows continuously, and user queries may refer to events observed at arbitrary timestamps. VideoLLM-online formulates streaming video dialogue with an online training objective~\cite{chen2024videollmonline}, while Dispider separates perception, decision, and reaction for active real-time interaction~\cite{qian2025dispider}. StreamChat, Flash-VStream, VideoChat-Online, LiveVLM, StreamForest, and ReKV further improve online context updating, memory organization, and long-horizon retrieval~\cite{liu2025streamchat,zhang2025flashvstream,huang2025videochatonline,ning2025livevlm,zeng2025streamforest,di2025rekv}. These methods mainly focus on causal context management and long-term reasoning. They do not directly reduce the ViT computation required to encode each incoming frame.

\noindent\textbf{Visual Token Compression.}~Many existing methods reduce visual tokens after ViT encoding through selection, pruning, resampling, or merging~\cite{chen2024fastv,xing2025pyramiddrop,yang2025visionzip,liu2025vidcom2,yuan2025unicomp,zhang2024sparsevlm,tao2024dycoke,zhuang2025st3,shen2025fastvid,shao2025holitom,fan2026flashvid,huang2024prunevid,du2026unified}. These approaches shorten the visual sequence consumed by the LLM and reduce downstream computation, but they leave ViT computation unchanged. Some video-oriented methods also rely on complete clips or jointly encoded frames, limiting their applicability when each frame must be processed upon arrival.
StreamingAssistant and FluxMem instead compress encoded tokens online through spatiotemporal pruning and hierarchical memory, respectively~\cite{jin2025streamingassistant,xie2026fluxmem}.
StreamingTOM and InfiniPot-V maintain bounded active memory during causal streaming, whereas StreamKV compresses and retrieves segments from the KV cache~\cite{chen2026streamingtom,kim2025infinipotv,chen2026streamkv}. These methods operate on encoded visual tokens or downstream KV caches and therefore do not reduce per-frame ViT computation.
\begin{figure*}[t]
\centering
\includegraphics[width=\textwidth]{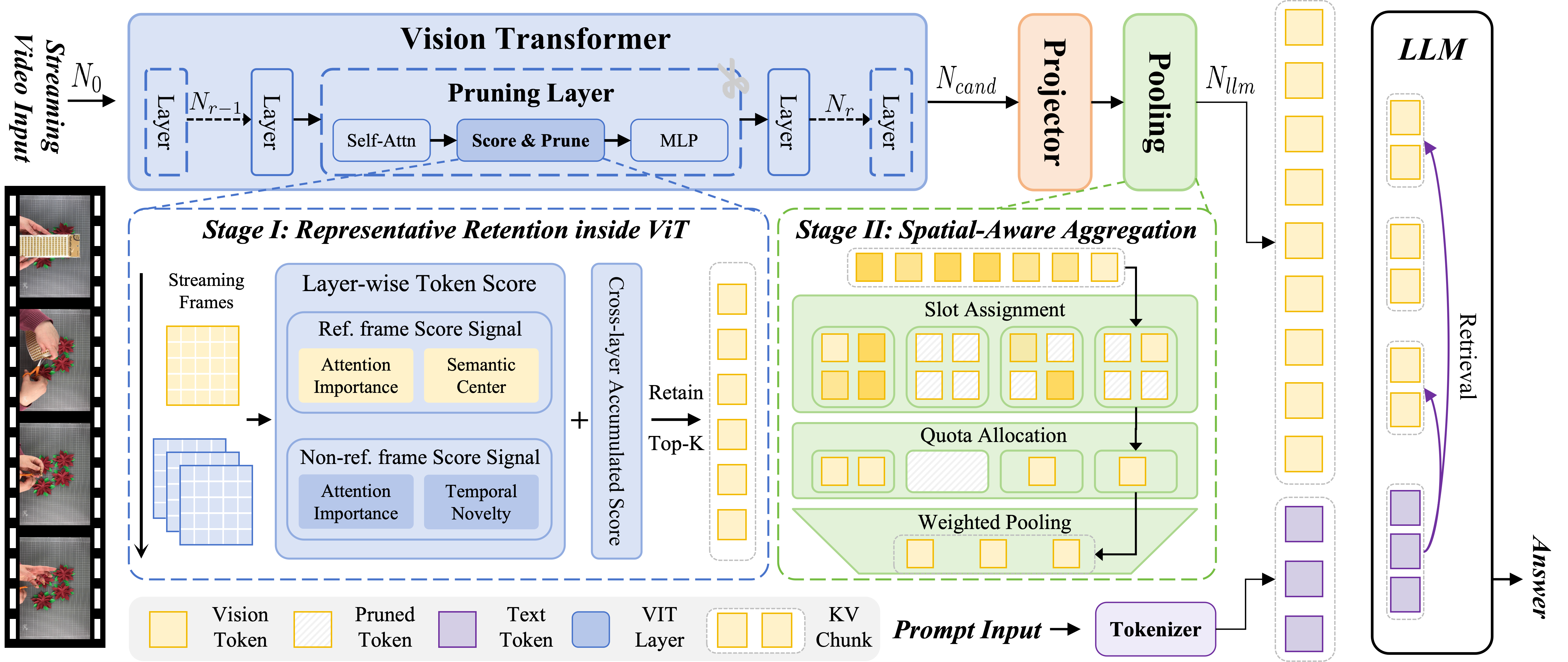}
\caption{Overview of SVP. At selected ViT layers, SVP scores current-frame tokens using attention importance and temporal novelty, progressively reducing the active sequence from $N_0$ through $N_1,\ldots,N_R=N_{\mathrm{cand}}$. After the multimodal projector, spatial-aware weighted pooling compresses the $N_{\mathrm{cand}}$ candidates into exactly $N_{\mathrm{llm}}$ visual tokens while preserving spatial coverage.}
\label{fig:framework}
\end{figure*}

Another line of work reduces computation within the visual encoder. DynamicViT progressively prunes image tokens using learned importance predictors, while EViT preserves attentive tokens and fuses inattentive tokens during image recognition~\cite{rao2021dynamicvit,liang2022not}. FlowCut analyzes how visual-token redundancy develops through layer-wise information flow~\cite{tong2025flowcut}. These methods are designed for images and do not use temporal information from a causal video stream. ToMe gradually merges similar tokens within Transformer layers, and EarlyTom performs frame merging inside the ViT followed by spatial token selection~\cite{bolya2023tome,wang2026earlytom}. Both methods reduce later computation by combining token representations. STC targets streaming Video-LLMs by reusing cached features from temporally similar frames and applying a separate token pruner before the LLM~\cite{wang2025stc}, yet a reused feature may deviate from the current frame once its content changes. SVP instead prunes tokens at selected ViT layers by attention importance and temporal novelty, so the retained features remain faithful to the current frame while a post-projector weighted pooling stage enforces the final LLM token budget.

\section{Method}
\label{sec:method}

\subsection{Overview}

In streaming video understanding, frames $\{x_1,x_2,\ldots\}$ arrive sequentially, and token reduction for frame $x_t$ can use only the frames observed up to time $t$. The ViT initially represents each frame as $N_0$ patch tokens, while the LLM finally receives $N_{\mathrm{llm}}$ visual tokens per frame. We introduce \textbf{SVP}, a training-free framework that separates the visual-encoding budget from the LLM token budget. As shown in Figure~\ref{fig:framework}, SVP progressively reduces the active sequence at $R$ selected layers under decreasing budgets $N_0>N_1>\cdots>N_R=N_{\mathrm{cand}}$, where $N_r$ determines the number of tokens processed until the next pruning layer.
SVP retains $N_{\mathrm{cand}}=\gamma N_{\mathrm{llm}}$ candidates,
where $\gamma\geq1$ sets the candidate pool size relative to the final budget.
These candidates complete visual encoding and pass through the multimodal
projector, after which spatial-aware weighted pooling aggregates them into exactly $N_{\mathrm{llm}}$ tokens while preserving spatial coverage.

\subsection{Progressive Token Pruning}
SVP prunes the visual token sequence at the $R$ selected layers, with budgets that decrease by an equal number of tokens at each pruning layer.

At the $r$-th pruning layer, all $N_{r-1}$ active tokens first participate in self-attention. SVP then scores them and retains the top $N_r$ tokens before the MLP, so the removed tokens skip the current MLP and all subsequent ViT layers.

The token score combines attention importance $a_i$ with a temporal novelty score $u_i$. The latter measures representativeness on reference frames and novelty on other frames. SVP measures attention importance by the attention a token receives from all active tokens across heads,
\begin{equation*}
a_i=\frac{1}{H N_{r-1}}\sum_{h=1}^{H}\sum_{j=1}^{N_{r-1}}A_h[j,i],
\end{equation*}
where $A_h$ is the self-attention map of head $h$ over the $N_{r-1}$ active tokens and $H$ is the number of heads.

This head-averaged score is reliable only when different heads emphasize similar tokens.
Let $p_h^{(\ell)}$ denote the attention distribution of head $h$ over tokens at layer $\ell$, and $\bar{p}^{(\ell)}$ its mean across heads; we measure head
agreement as $g^{(\ell)}=\frac{1}{H}\sum_{h}\cos(p_h^{(\ell)},\bar{p}^{(\ell)})$.
Figure~\ref{fig:layer13_attention} shows that agreement rises after layer 13, so SVP starts pruning from this layer.

Each pruning layer maintains a history bank $\mathcal{B}$ that stores the features of tokens retained from the most recent $T$ frames. Starting with the first frame, SVP designates reference frames at a fixed interval and resets the bank at each reference frame.
Each token is represented by the mean of its key vectors across attention heads, $\phi_i=\operatorname{Mean}_{h} k_{h,i}$, where $k_{h,i}$ is the key vector of token $i$ in head $h$. This averaging keeps the comparison dimension low.
On a reference frame, let $\mu$ be the mean token feature within that frame. SVP defines the temporal novelty score as
\begin{equation*}
u_i=
\begin{cases}
\cos(\phi_i,\mu), & \text{reference frames},\\
1-\max\limits_{b\in\mathcal{B}}\cos(\phi_i,b), & \text{other frames}.
\end{cases}
\end{equation*}
On a reference frame, a larger $u_i$ favors representative current content. On other frames, it indicates greater novelty relative to retained history. Because the bank contains only tokens that survived pruning, chained comparisons over a long stream can drift. Periodic reference frames reinitialize the comparison, while the bank slides over the most recent $T$ frames between resets. The supplementary material evaluates the reference interval.

SVP then applies min-max normalization to the two scores separately and averages them
\begin{equation*}
s_i =
\frac{1}{2}\operatorname{Norm}(a_i)
+
\frac{1}{2}\operatorname{Norm}(u_i).
\end{equation*}

Since scores estimated at a single layer can be unstable, SVP smooths the score of each token that remains active across pruning layers with an exponential moving average
\begin{equation*}
\bar{s}_i \leftarrow \eta\,s_i + (1-\eta)\,\bar{s}_i,
\end{equation*}
where the score smoothing coefficient $\eta$ controls the weight of the current score and $\bar{s}_i$ is initialized to $s_i$ at the first pruning layer. For Qwen3-VL, whose vision merger combines each $2\times2$ patch group into one visual token, SVP treats each merger group as a pruning unit and computes both scores on the mean feature of its member tokens.

SVP ranks the tokens by $\bar{s}_i$ and selects the top $N_r$ tokens.
The retained tokens are restored to their original sequence order before
entering the MLP, and their features $\phi_i$ are added to the bank for
subsequent frames.

The last pruning layer retains the candidate pool of $N_{\mathrm{cand}}$ tokens, leaving the final pooling stage to enforce the LLM token budget. After the $r$-th pruning layer, the model processes $N_r$ instead of $N_0$ tokens, reducing both the quadratic self-attention cost and the linear MLP cost.

\subsection{Spatial-Aware Weighted Pooling}
After ViT encoding and multimodal projection, SVP compresses the $N_{\mathrm{cand}}$ retained candidates into exactly $N_{\mathrm{llm}}$ output tokens in three steps.

First, to preserve spatial coverage, SVP partitions the original patch grid into $N_{\mathrm{llm}}$ contiguous spatial slots of nearly equal size and assigns each candidate according to its original position. The partition is deterministic and precomputed once for a given grid size.

Next, SVP allocates one output token to each non-empty slot. The remaining budget is distributed according to the accumulated token scores within each slot, with decreasing priority as a slot receives more outputs and without exceeding its number of candidates. This preserves every surviving region while giving more capacity to regions with larger accumulated scores.

Finally, SVP sorts the candidates within each slot by score and assigns them to the allocated output groups in an interleaved manner, where consecutively ranked candidates go to different groups, so that high-scoring candidates are spread across different output tokens rather than concentrated in one. Each group $G$ produces one token through score-weighted pooling
\begin{equation*}
y_G=\sum_{i\in G}\frac{\exp(\bar{s}_i)}{\sum_{j\in G}\exp(\bar{s}_j)}\,v_i.
\end{equation*}
Here, $v_i$ is the projected feature of candidate $i$. Unlike selecting the top $N_{\mathrm{llm}}$ candidates directly, this weighted pooling allows every retained candidate to contribute to the final visual sequence. Because each of the $N_{\mathrm{llm}}$ allocated groups produces one pooled feature, the output contains exactly $N_{\mathrm{llm}}$ tokens while retaining coverage of every non-empty spatial slot. These pooled features are passed to the LLM.

\begin{table*}[!t]
\centering
\setlength{\tabcolsep}{2.2pt}
\begin{tabular}{@{}l|c|cc|cc|ccc|cc@{}}
\toprule
\multicolumn{1}{c|}{\multirow{2}{*}{\raisebox{-2.0ex}[0pt][0pt]{\bf Method}}} &
\multirow{2}{*}{\raisebox{-2.0ex}[0pt][0pt]{\makecell{\bf Retention\\\bf ratio}}} &
\multicolumn{2}{c|}{\bf Streaming $\uparrow$} &
\multicolumn{2}{c|}{\bf Streaming Avg. $\uparrow$} &
\multicolumn{3}{c|}{\bf Offline $\uparrow$} &
\multicolumn{2}{c}{\bf Offline Avg. $\uparrow$} \\
\cmidrule(lr){3-4}\cmidrule(lr){5-6}\cmidrule(lr){7-9}\cmidrule(lr){10-11}
\multicolumn{1}{c|}{} & & \makecell{\bf Streaming\\\bf Bench} & \makecell{\bf OVO\\\bf Bench}  & \bf Score & \bf Rel.(\%) & \bf EgoSchema & \bf MLVU & \bf Video-MME & \bf Score & \bf Rel.(\%) \\
\midrule
\methodref{ReKV}{ICLR'25} & 100\% & 69.1 & 52.6 & 60.8 & 100.0 & 57.7 & 68.6 & 57.7 & 61.3 & 100.0 \\
\midrule
\methodref{ToMe}{ICLR'23} & \multirow{7}{*}{30\%} & 62.0 & 48.8 & 55.4 & 91.1 & 58.2 & 64.1 & 54.1 & 58.8 & 95.9 \\
\methodref{VisionZip}{CVPR'25} & & 62.7 & 50.4 & 56.5 & 92.9 & 60.3 & 62.9 & 53.7 & 59.0 & 96.2 \\
\methodref{VidCom$^2$}{EMNLP'25} & & 65.4 & 50.9 & 58.1 & 95.6 & 60.6 & 67.7 & \underline{57.2} & 61.8 & 100.8 \\
\methodref{EarlyTom}{CVPR'26} & & \underline{67.1} & 51.3 & \underline{59.2} & \underline{97.4} & \textbf{61.1} & \underline{68.1} & 56.7 & \underline{61.9} & \underline{100.9} \\
\methodref{UniComp}{CVPR'26} & & 66.8 & \textbf{51.5} & \underline{59.2} & \underline{97.4} & 59.7 & \textbf{68.5} & 56.9 & 61.7 & 100.7 \\
\methodref{STC}{CVPR'26} & & 64.1 & 50.2 & 57.1 & 93.9 & 59.8 & 66.7 & 56.8 & 61.1 & 99.7 \\
\bf Ours & & \textbf{67.4} & \underline{51.4} & \textbf{59.4} & \textbf{97.7} & \underline{60.7} & \textbf{68.5} & \textbf{57.6} & \textbf{62.3} & \textbf{101.6} \\
\midrule
\methodref{ToMe}{ICLR'23} & \multirow{7}{*}{20\%} & 60.3 & 47.7 & 54.0 & 88.8 & 57.2 & 61.7 & 53.0 & 57.3 & 93.5 \\
\methodref{VisionZip}{CVPR'25} & & 59.8 & 48.3 & 54.0 & 88.8 & 58.7 & 62.7 & 52.6 & 58.0 & 94.6 \\
\methodref{VidCom$^2$}{EMNLP'25} & & 64.6 & 48.4 & 56.5 & 92.9 & \underline{60.9} & 66.1 & 56.0 & 61.0 & 99.5 \\
\methodref{EarlyTom}{CVPR'26} & & \underline{66.4} & \underline{50.0} & \underline{58.2} & \underline{95.7} & 60.7 & \textbf{67.7} & \underline{56.4} & \underline{61.6} & \underline{100.5} \\
\methodref{UniComp}{CVPR'26} & & 65.8 & 47.5 & 56.7 & 93.3 & 58.0 & \underline{66.6} & 55.3 & 59.9 & 97.7 \\
\methodref{STC}{CVPR'26} & & 63.1 & 48.4 & 55.8 & 91.8 & 59.7 & 65.6 & 55.8 & 60.3 & 98.4 \\
\bf Ours & & \textbf{66.7} & \textbf{50.9} & \textbf{58.8} & \textbf{96.7} & \textbf{61.0} & \textbf{67.7} & \textbf{57.0} & \textbf{61.9} & \textbf{101.0} \\
\midrule
\methodref{ToMe}{ICLR'23} & \multirow{7}{*}{10\%} & 59.2 & 44.9 & 52.0 & 85.5 & 55.8 & 61.9 & 51.1 & 56.3 & 91.8 \\
\methodref{VisionZip}{CVPR'25} & & 53.9 & 42.0 & 48.0 & 78.9 & 52.7 & 52.5 & 45.8 & 50.3 & 82.1 \\
\methodref{VidCom$^2$}{EMNLP'25} & & 61.6 & 46.1 & 53.8 & 88.5 & 57.6 & 63.1 & 53.2 & 58.0 & 94.6 \\
\methodref{EarlyTom}{CVPR'26} & & 61.2 & \underline{47.2} & 54.2 & 89.1 & \underline{59.5} & 64.1 & 54.7 & 59.4 & 96.9 \\
\methodref{UniComp}{CVPR'26} & & \textbf{63.8} & 45.9 & \underline{54.8} & \underline{90.1} & 57.6 & \textbf{66.5} & \underline{55.5} & \underline{59.8} & \underline{97.6} \\
\methodref{STC}{CVPR'26} & & 60.6 & 44.7 & 52.6 & 86.5 & 57.1 & 60.8 & 52.7 & 56.8 & 92.7 \\
\bf Ours & & \underline{63.5} & \textbf{49.6} & \textbf{56.6} & \textbf{93.1} & \textbf{60.1} & \underline{65.9} & \textbf{55.6} & \textbf{60.6} & \textbf{98.9} \\
\bottomrule
\end{tabular}
\caption{Streaming and Offline Evaluation on LLaVA-OneVision-7B. Streaming Avg. averages StreamingBench Overall and OVO-Bench Overall; Offline Avg. averages EgoSchema, MLVU Overall, and Video-MME Overall. Rel.(\%) is normalized by the uncompressed ReKV row. Best results are in bold, and second-best results are underlined; tied best values are all shown in bold.}
\label{tab:llava_streaming_results}
\end{table*}

\section{Experiments}

\subsection{Experimental Settings}

\noindent\textbf{Implementations.}~
We evaluate SVP under an offline-to-streaming adaptation of the ReKV framework~\cite{di2025rekv} on two backbones, LLaVA-OneVision-7B~\cite{li2024llava} and Qwen3-VL-8B-Instruct~\cite{bai2025qwen3vl}.
For both backbones, each frame is represented by 196 visual tokens in the uncompressed setting, and the retention ratio of all methods is defined with respect to these 196 tokens entering the LLM, while pruning inside the ViT operates on the denser patch sequence before the projector.

For a consistent comparison, all benchmarks are evaluated under an incremental input protocol, where frames are sampled at 0.5 FPS and appended in temporal order.
Streaming-compatible methods, including ToMe, VisionZip, STC, and SVP, process each incoming frame immediately and causally, without accessing future frames.
Offline-oriented baselines jointly compress every four accumulated frames.
This window gives them the cross-frame context they require while keeping their buffering delay minimal, enabling a comparison as fair as possible under the streaming protocol.
All efficiency measurements are conducted on a single NVIDIA GeForce RTX 5090 GPU.
Unless otherwise specified, SVP starts pruning at ViT layer 13 with an interval of four layers, and uses a history bank covering the two most recent frames, a reference-frame interval of 8, a score smoothing coefficient $\eta=0.8$, and a candidate pool multiplier $\gamma=4$; all default hyperparameters are tuned solely on StreamingBench and fixed elsewhere.

\noindent\textbf{Benchmarks and Baselines.}~
We evaluate SVP on both streaming and offline video understanding benchmarks.
For streaming evaluation, we use StreamingBench~\cite{lin2024streamingbench} and OVO-Bench~\cite{niu2025ovobench}.
StreamingBench evaluates online perception and reasoning over object, action, spatial, event, counting, text-rich, and causal tasks, while OVO-Bench emphasizes real-time perception, backward tracing, and forward active responding.
For offline long-video evaluation, we use EgoSchema~\cite{mangalam2023egoschema}, MLVU~\cite{zhou2025mlvu}, and Video-MME~\cite{fu2025videomme}, covering egocentric reasoning, diverse long-video understanding skills, and question answering across different video durations.

We compare SVP with representative training-free visual token compression baselines from two categories.
Streaming-compatible baselines include ToMe~\cite{bolya2023tome}, which merges similar tokens inside the ViT, VisionZip~\cite{yang2025visionzip}, which selects informative visual tokens for the language model on a per-frame basis, and STC~\cite{wang2025stc}, which reduces temporal redundancy with cached visual features in streaming Video-LLMs.
Offline-oriented baselines include VidCom$^2$~\cite{liu2025vidcom2}, which adaptively adjusts frame-level compression according to frame uniqueness, UniComp~\cite{yuan2025unicomp}, which performs joint compression over accumulated visual inputs, and EarlyTom~\cite{wang2026earlytom}, which merges tokens from temporally adjacent frames inside the ViT.
Uncompressed ReKV results are included as reference rows under the same evaluation protocol.

\subsection{Main Results}

\noindent\textbf{Main Comparison on LLaVA-OneVision.}~
Table~\ref{tab:llava_streaming_results} compares SVP with training-free visual token compression baselines on LLaVA-OneVision.
SVP achieves the best Streaming Avg. and Offline Avg. among compressed methods at all three retention ratios, and even surpasses the uncompressed reference in Offline Avg. at 30\% and 20\%, suggesting that removing redundant visual tokens does not necessarily sacrifice the visual information available for long-video question answering.
The advantage of SVP widens as the token budget tightens, with the Streaming Avg. margin over the strongest baseline growing from 0.2 at 30\% to 1.8 at 10\%, since prematurely discarded visual information is hardest to recover under aggressive compression.
Against STC, the most directly comparable method that also causally reduces ViT computation, SVP leads the Streaming Avg. by 2.3, 3.0, and 4.0 points at 30\%, 20\%, and 10\% retention.
On individual benchmarks, SVP occasionally ranks second.
For example, on StreamingBench at 10\%, UniComp can exploit cross-frame
context by jointly compressing a four-frame window.
Nevertheless, SVP still leads the overall Streaming Avg.\ by 1.8 points.

\begin{table*}[!t]
\centering
\setlength{\tabcolsep}{2.2pt}
\begin{tabular}{@{}l|c|cc|cc|ccc|cc@{}}
\toprule
\multicolumn{1}{c|}{\multirow{2}{*}{\raisebox{-2.0ex}[0pt][0pt]{\bf Method}}} &
\multirow{2}{*}{\raisebox{-2.0ex}[0pt][0pt]{\makecell{\bf Retention\\\bf ratio}}} &
\multicolumn{2}{c|}{\bf Streaming $\uparrow$} &
\multicolumn{2}{c|}{\bf Streaming Avg. $\uparrow$} &
\multicolumn{3}{c|}{\bf Offline $\uparrow$} &
\multicolumn{2}{c}{\bf Offline Avg. $\uparrow$} \\
\cmidrule(lr){3-4}\cmidrule(lr){5-6}\cmidrule(lr){7-9}\cmidrule(lr){10-11}
\multicolumn{1}{c|}{} & & \makecell{\bf Streaming\\\bf Bench} & \makecell{\bf OVO\\\bf Bench}  & \bf Score & \bf Rel.(\%) & \bf EgoSchema & \bf MLVU & \bf Video-MME & \bf Score & \bf Rel.(\%) \\
\midrule
\methodref{ReKV}{ICLR'25} & 100\% & 74.8 & 52.6 & 63.7 & 100.0 & 67.1 & 69.0 & 62.7 & 66.3 & 100.0 \\
\midrule
\methodref{VidCom$^2$}{EMNLP'25} & \multirow{4}{*}{30\%} & 71.5 & 48.9 & 60.2 & 94.5 & 65.5 & 65.4 & 61.4 & 64.1 & 96.7 \\
\methodref{STC-Pruner}{CVPR'26} & & 71.9 & \underline{49.1} & 60.5 & 95.0 & 65.6 & 65.8 & 61.3 & 64.2 & 96.8 \\
\methodref{UniComp}{CVPR'26} & & \underline{72.1} & \underline{49.1} & \underline{60.6} & \underline{95.1} & \underline{67.0} & \underline{66.2} & \underline{61.6} & \underline{64.9} & \underline{97.9} \\
\bf Ours & & \textbf{72.2} & \textbf{50.2} & \textbf{61.2} & \textbf{96.1} & \textbf{67.1} & \textbf{67.9} & \textbf{61.7} & \textbf{65.6} & \textbf{98.9} \\
\midrule
\methodref{VidCom$^2$}{EMNLP'25} & \multirow{4}{*}{20\%} & \underline{70.3} & 47.1 & 58.7 & 92.2 & 64.4 & 64.4 & 59.4 & 62.7 & 94.6 \\
\methodref{STC-Pruner}{CVPR'26} & & \underline{70.3} & \underline{47.2} & \underline{58.8} & \underline{92.3} & 64.6 & 63.7 & \underline{59.9} & 62.7 & 94.6 \\
\methodref{UniComp}{CVPR'26} & & 69.1 & 46.7 & 57.9 & 90.9 & \underline{65.0} & \underline{65.4} & 59.8 & \underline{63.4} & \underline{95.6} \\
\bf Ours & & \textbf{71.5} & \textbf{49.2} & \textbf{60.3} & \textbf{94.7} & \textbf{66.9} & \textbf{66.5} & \textbf{60.6} & \textbf{64.7} & \textbf{97.6} \\
\midrule
\methodref{VidCom$^2$}{EMNLP'25} & \multirow{4}{*}{10\%} & 65.8 & 43.9 & 54.8 & 86.0 & 62.4 & 59.7 & 57.4 & 59.8 & 90.2 \\
\methodref{STC-Pruner}{CVPR'26} & & 65.3 & 43.5 & 54.4 & 85.4 & 63.1 & 60.3 & 56.4 & 59.9 & 90.3 \\
\methodref{UniComp}{CVPR'26} & & \underline{66.4} & \underline{44.9} & \underline{55.7} & \underline{87.4} & \underline{64.3} & \underline{62.6} & \textbf{58.2} & \underline{61.7} & \underline{93.1} \\
\bf Ours & & \textbf{68.5} & \textbf{48.2} & \textbf{58.4} & \textbf{91.7} & \textbf{66.1} & \textbf{64.7} & \underline{58.0} & \textbf{62.9} & \textbf{94.9} \\
\bottomrule
\end{tabular}
\caption{Streaming and Offline Evaluation on Qwen3-VL-8B-Instruct. Streaming Avg. averages StreamingBench Overall and OVO-Bench Overall; Offline Avg. averages EgoSchema, MLVU Overall, and Video-MME Overall. Rel.(\%) is normalized by the uncompressed ReKV row.}
\label{tab:qwen_streaming_results}
\end{table*}

\noindent\textbf{Cross-Backbone Generalization.}~
Table~\ref{tab:qwen_streaming_results} evaluates SVP on Qwen3-VL-8B-Instruct, whose visual encoder and token processing pipeline differ from LLaVA-OneVision.
We compare with competitive baselines from each category in Table~\ref{tab:qwen_streaming_results}, and include additional Qwen3-VL comparisons (VisionZip, ToMe, EarlyTom, and full STC) in the supplementary material.
SVP again achieves the best Streaming Avg. and Offline Avg. among compressed methods at every retention ratio, with the streaming margin over the strongest baseline growing from 0.6 at 30\% to 2.7 at 10\%, even larger than on LLaVA-OneVision.
On the offline side, SVP stays close to the uncompressed reference across budgets.
These results suggest that the causal scoring and two-stage compression design of SVP generalize across Video-LLM backbones rather than exploiting properties of a specific encoder.

\begin{table}[!t]
\centering
\setlength{\tabcolsep}{1.8pt}
\small
\begin{tabular}{@{}lccccc@{}}
\toprule
\bf Method &
\makecell{\bf Visual\\\bf GFLOPs $\downarrow$} &
\makecell{\bf ViT Enc.\\\bf Latency $\downarrow$} &
\makecell{\bf Proj.+Comp.\\\bf Latency $\downarrow$} &
\makecell{\bf Tok/s\\$\uparrow$} &
\makecell{\bf Score\\$\uparrow$} \\
\midrule
ReKV & 1283.6 & 34.3 & 3.7 & 37.9 & 60.8 \\
\midrule
STC & \bf 840.5 & \underline{29.8} & \underline{6.6} & \underline{42.7} & 52.6 \\
UniComp & 1283.6 & 34.3 & 7.3 & 40.2 & \underline{54.8} \\
\bf Ours & \underline{982.1} & \bf 28.0 & \bf 5.0 & \bf 43.3 & \bf 56.6 \\
\bottomrule
\end{tabular}
\caption{
Efficiency comparison on LLaVA-OneVision-7B under the 20-token
(10\%) retention setting.
Visual GFLOPs, ViT Enc.\ latency, and Proj.+Comp.\ latency (ms)
are measured per 4-frame chunk,
and the latencies include the overhead of token scoring and selection;
Tok/s denotes decoding throughput.
Score denotes the Streaming Avg.\ from Table~\ref{tab:llava_streaming_results}.
}
\label{tab:efficiency_results}
\end{table}

\noindent\textbf{Efficiency and Complexity.}~
Table~\ref{tab:efficiency_results} compares efficiency on LLaVA-OneVision-7B at 10\% retention against the strongest streaming and offline baselines, STC and UniComp.
UniComp keeps the same ViT encoding cost as the uncompressed reference since it compresses tokens only after the encoder, whereas SVP cuts visual GFLOPs by 23.5\% and ViT encoding latency by 18.4\%.
STC reports lower raw GFLOPs by reusing cached features, yet SVP encodes faster and scores 4.0 points higher in Streaming Avg., achieving the best trade-off between accuracy and encoding latency among all compared methods.
The scoring overhead at the pruning layers is already included in the ViT encoding latency, and the pooling overhead after the projector, reflected in the Proj.+Comp. column, is also small.
SVP also reaches the highest decoding throughput of 43.3 tokens/s among all compared methods.

\begin{figure}[t]
    \centering
    \includegraphics[width=\linewidth]{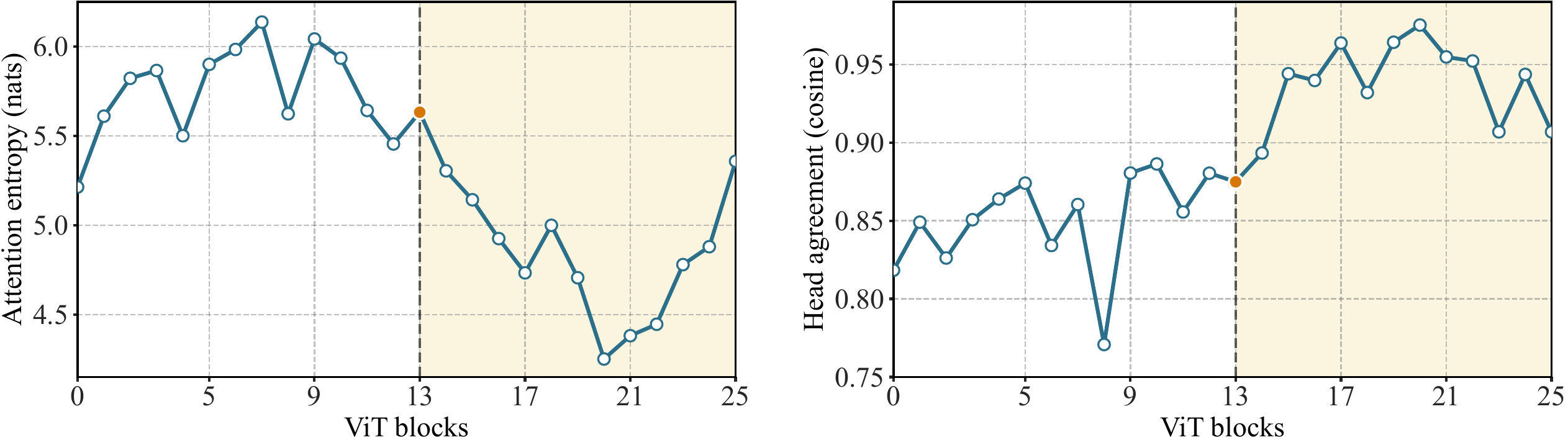}
    \caption{Layer-wise attention concentration and head agreement. The dashed line marks Layer~13, after which attention entropy generally decreases and agreement across attention heads increases.}
    \label{fig:layer13_attention}
\end{figure}

\subsection{Ablation Studies}
\label{sec:ablation}
\begin{table*}[!t]
\centering
\setlength{\tabcolsep}{3.0pt}
\small
\begin{tabular}{ll|ccccc|c}
\toprule
\bf Design Factor & \bf Configuration &
\makecell{\bf Streaming\\\bf Bench $\uparrow$} &
\makecell{\bf OVO\\\bf Bench $\uparrow$} &
\makecell{\bf Ego\\\bf Schema $\uparrow$} &
\bf MLVU $\uparrow$ &
\makecell{\bf Video\\\bf MME $\uparrow$} &
\bf Avg. $\uparrow$ \\
\midrule
\multirow{3}{*}{Scoring signal}
& Attention importance & 63.9 & \underline{50.1} & 59.3 & \underline{66.5} & \underline{56.5} & \underline{59.3} \\
& Temporal novelty & \underline{64.6} & 49.9 & \underline{59.6} & 65.8 & 54.8 & 58.9 \\
& \bf Attention-novelty fusion & \textbf{66.7} & \textbf{50.9} & \textbf{61.0} & \textbf{67.7} & \textbf{57.0} & \textbf{60.7} \\
\midrule
\multirow{3}{*}{\makecell[l]{Temporal novelty\\representation}}
& Hidden-state features & \underline{65.8} & \underline{51.1} & \textbf{61.3} & 66.6 & 56.9 & \underline{60.3} \\
& Flattened key features & 65.7 & \textbf{51.9} & 60.8 & \textbf{68.0} & \textbf{57.1} & \textbf{60.7} \\
& \bf Mean key features & \textbf{66.7} & 50.9 & \underline{61.0} & \underline{67.7} & \underline{57.0} & \textbf{60.7} \\
\midrule
\multirow{3}{*}{Candidate reduction}
& Direct token selection & 64.0 & 49.8 & 59.8 & 62.9 & 54.9 & 58.3 \\
& Global weighted pooling & \underline{65.5} & \textbf{51.0} & \textbf{61.2} & \underline{65.7} & \underline{56.3} & \underline{59.9} \\
& \bf Spatial-aware weighted pooling & \textbf{66.7} & \underline{50.9} & \underline{61.0} & \textbf{67.7} & \textbf{57.0} & \textbf{60.7} \\
\midrule
\multirow{2}{*}{Pruning stage}
& Full ViT + post-ViT pruning & 65.6 & \textbf{51.0} & \textbf{61.0} & 66.6 & 56.7 & 60.2 \\
& \bf Progressive in-ViT pruning & \textbf{66.7} & 50.9 & \textbf{61.0} & \textbf{67.7} & \textbf{57.0} & \textbf{60.7} \\
\bottomrule
\end{tabular}
\caption{Main ablation studies on LLaVA-OneVision-7B at 20\% retention. Avg.\ is the mean of the five benchmark scores.}
\label{tab:main_ablation_studies}
\end{table*}

\begin{figure*}[t]
\centering
\setlength{\tabcolsep}{2pt}
\begin{tabular}{@{}cccc@{}}
\includegraphics[width=0.24\textwidth]{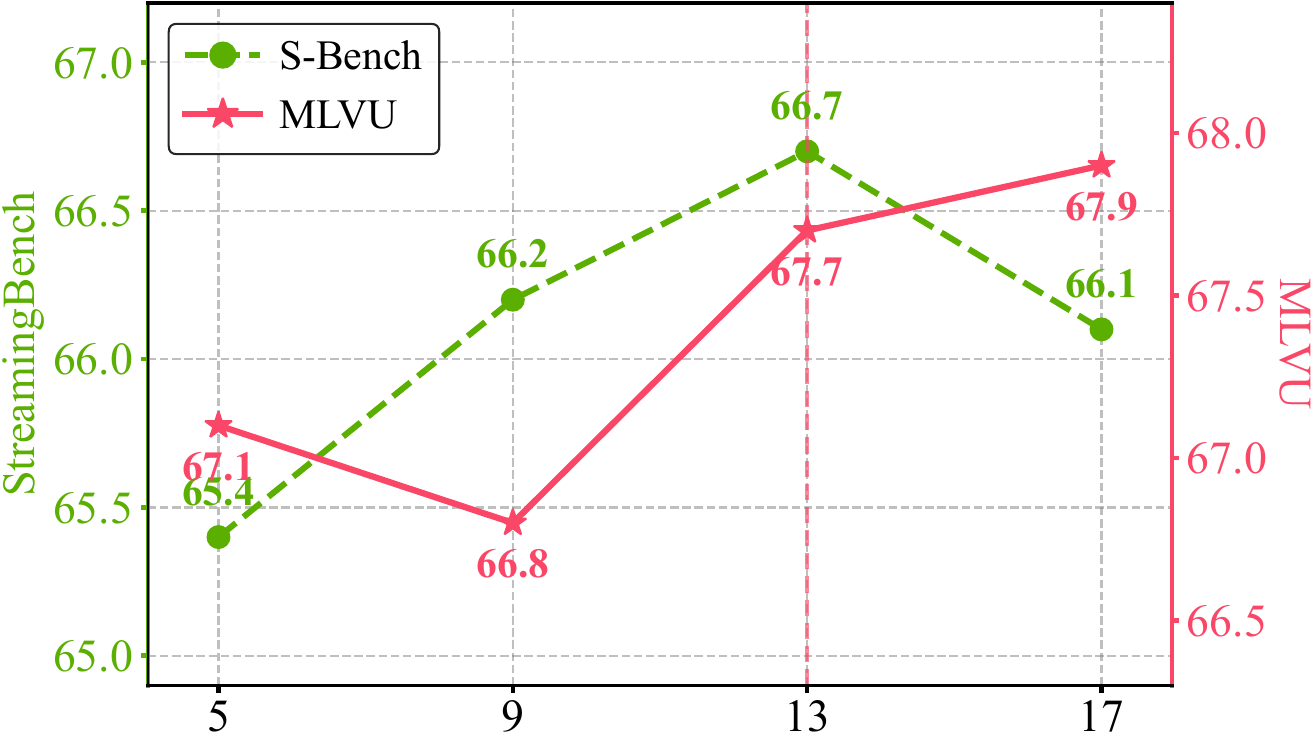} &
\includegraphics[width=0.24\textwidth]{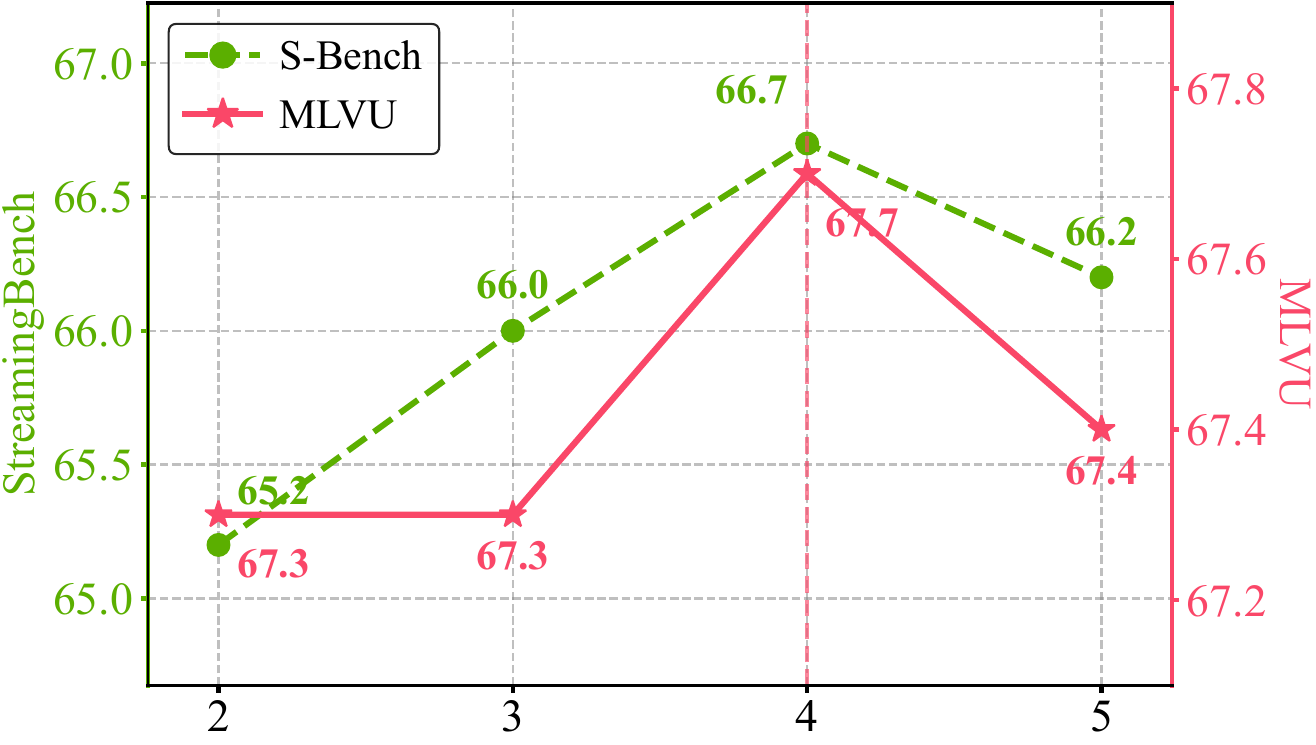} &
\includegraphics[width=0.24\textwidth]{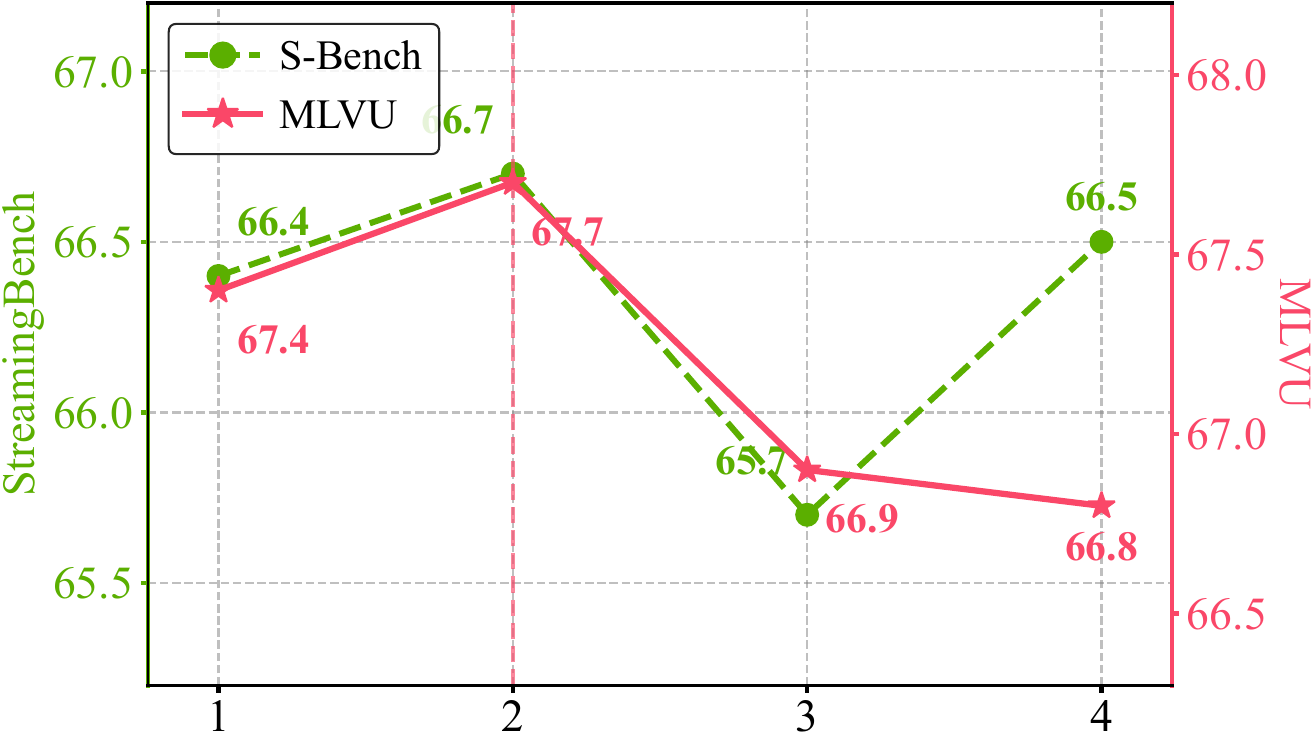} &
\includegraphics[width=0.24\textwidth]{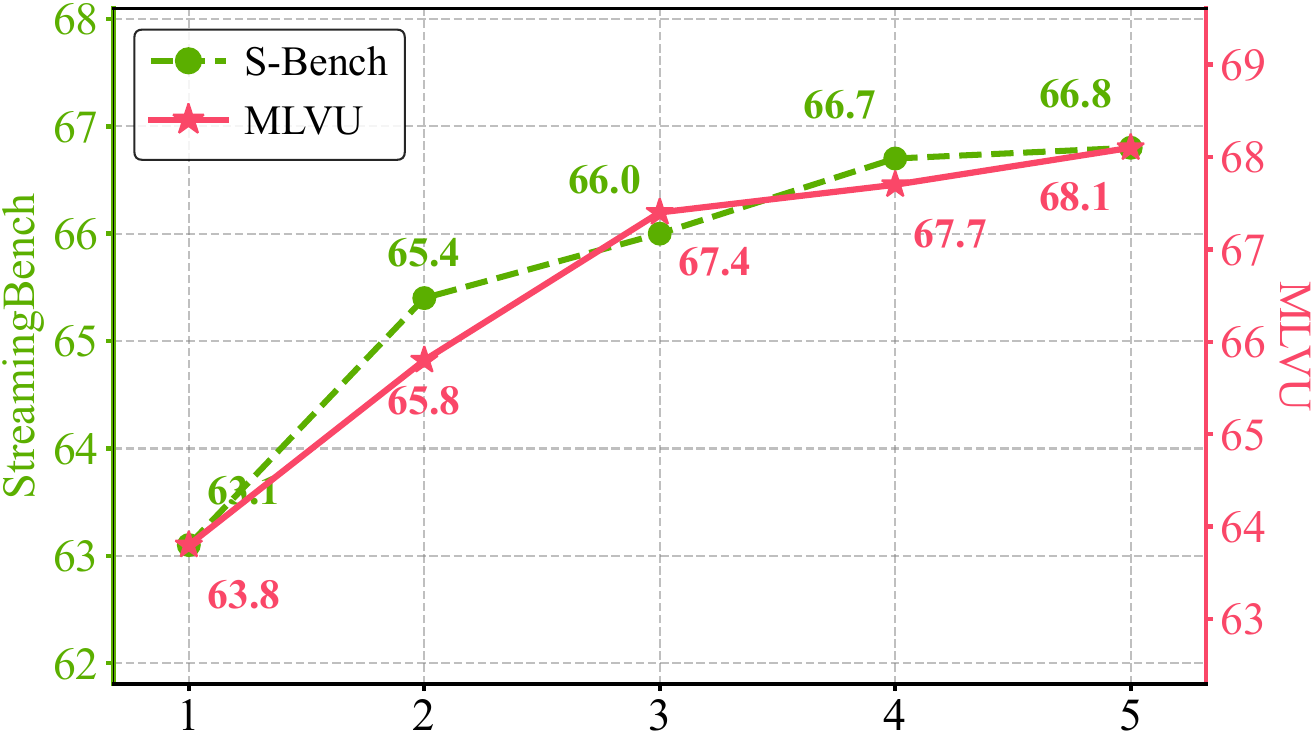} \\
\small (a) Start layer & \small (b) Pruning interval & \small (c) Comparison frames & \small (d) Candidate pool multiplier $\gamma$
\end{tabular}
\caption{Hyperparameter sensitivity of SVP on LLaVA-OneVision-7B at
20\% retention: (a) pruning start layer, (b) pruning layer interval,
(c) number of historical comparison frames, and (d) candidate pool multiplier $\gamma$.
}
\label{fig:hyperparam}
\end{figure*}

\noindent\textbf{Attention and Temporal Novelty Signals.}~
The first block of Table~\ref{tab:main_ablation_studies} verifies the necessity of combining attention importance with causal temporal novelty.
Attention-only scoring preserves tokens that receive high attention within the current ViT layer, but it cannot identify content that is redundant with previously retained frames. Novelty-only scoring favors temporally distinct tokens, but may overlook current-frame cues that are important for downstream reasoning.
Combining the two signals achieves the best result on every reported benchmark, improving the five-benchmark average by 1.4 and 1.8 points over attention-only and novelty-only scoring.

\noindent\textbf{Temporal Novelty Representation.}~
The second block studies the feature space used to compute temporal similarity against the history bank. Hidden-state features provide a competitive baseline, while key-based representations yield stronger overall results.
Flattened key features achieve the best scores on OVO-Bench, MLVU, and Video-MME, but require similarity computation in the full 1152-dimensional key space.
Mean key features average attention heads into a compact 72-dimensional representation, matching the 60.7 average of flattened keys. With a fused Triton kernel, mean-key similarity computation is about 11.2\% faster, so we use mean key features by default.

\noindent\textbf{Spatial-Aware Weighted Pooling.}~
The third block evaluates how to compress the retained ViT candidates to the final token budget after the projector.
Direct token selection drops unselected candidates, yielding an average score of 58.3.
Global weighted pooling lets every candidate contribute according to its score and improves the average to 59.9, but without spatial constraints, a few high-scoring regions can consume most of the final budget while other retained regions lose representation.
Spatial-aware weighted pooling addresses this by assigning one output token to each non-empty spatial slot before distributing the remaining budget according to the sum of token scores in each slot, reaching the best average of 60.7.

\noindent\textbf{In-ViT vs.\ Post-ViT Pruning.}~
The final block compares SVP against a matched post-ViT pruning control (full ViT with identical scoring, candidates, and pooling), improving the five-benchmark average from 60.2 to 60.7 while cutting ViT compute by 20.7\%.

\noindent\textbf{Pruning Schedule.}~
Figure~\ref{fig:hyperparam}(a) and (b) show that SVP performs best with a moderately late pruning start layer and a moderate pruning interval of four ViT layers.
Starting too early degrades performance, while delaying pruning further brings little benefit.
Figure~\ref{fig:layer13_attention} further shows how attention distributions evolve across the vision encoder.
After layer 13, attention entropy generally decreases while head agreement increases, suggesting that attention becomes more concentrated and more consistent across heads.
Together with the start-layer ablation, these trends motivate using layer 13 as the first pruning layer.

\noindent\textbf{Historical Comparison Frames.}~
Figure~\ref{fig:hyperparam}(c) studies how many recent frames the
history bank should cover for temporal novelty estimation. Two
comparison frames perform best on StreamingBench and transfer well to MLVU. A
single frame provides too little recent history for reliable novelty
estimation, while a longer history keeps stale content in the
comparison, so genuinely new tokens risk being dismissed as
redundant. Sensitivity to the reference-frame interval and the score
smoothing coefficient $\eta$ is reported in the supplementary
material, where a moderate interval of 8 frames and mild score
smoothing across pruning layers perform best.

\noindent\textbf{Candidate Pool Size.}~
Figure~\ref{fig:hyperparam}(d) studies how the candidate pool size affects final pooling, with the multiplier $\gamma$ setting the number of retained ViT candidates relative to the final token budget.
When $\gamma=1$, the ViT stage already reduces the sequence to the final budget, leaving little room for the pooling stage to aggregate additional tokens that may still carry fine-grained visual information.
Increasing $\gamma$ to 4 substantially improves StreamingBench and consistently benefits MLVU, whereas $\gamma=5$ yields marginal gains at higher ViT and pooling cost; we therefore use $\gamma=4$.

\section{Conclusion}

We presented StreamViT-Prune (SVP), a training-free causal token reduction framework for streaming Video-LLMs. Leveraging the streaming context, SVP retains only important or temporally novel tokens inside the ViT to keep features faithful to the current frame, and applies spatial-aware weighted pooling after the projector to decouple encoder acceleration from LLM token-budget control. Extensive experiments across five benchmarks and two Video-LLM backbones show strong accuracy-efficiency trade-offs under tight budgets, highlighting causal in-ViT pruning as an effective direction for real-time video understanding.

\bibliography{main}

\clearpage
\raggedbottom
\appendix
\setcounter{secnumdepth}{1}

\section{Benchmarks and Compared Methods}
\label{sec:benchmarks}

\subsection{Benchmark Details}

We evaluate \methodname{} on two streaming benchmarks and three offline
long-video benchmarks.

\begin{itemize}
\item \textbf{OVO-Bench}~\cite{niu2025ovobench} evaluates temporally aware online video
understanding. It contains 644 videos ranging from several minutes to half an
hour and 2,814 human-curated timestamped annotations. Its 12 tasks are organized
into Backward Tracing, Real-Time Visual Perception, and Forward Active
Responding.

\item \textbf{StreamingBench}~\cite{lin2024streamingbench} evaluates streaming video understanding with 900
videos and 4,500 human-curated QA pairs. Its 18 tasks span Real-Time Visual
Understanding, Omni-Source Understanding, and Contextual Understanding.
Questions are issued at specified timestamps, so models answer using only the
video observed up to that point.

\item \textbf{EgoSchema}~\cite{mangalam2023egoschema} evaluates long-form egocentric video reasoning. It is
built from more than 250 hours of first-person video and contains over 5,000
human-curated multiple-choice questions. Each question is paired with a
three-minute clip and five answer options.

\item \textbf{Video-MME}~\cite{fu2025videomme} evaluates video understanding across a wide range of
durations. It contains 900 videos and 2,700 multiple-choice questions spanning
six domains, with videos from 11 seconds to one hour divided into short, medium,
and long subsets.

\item \textbf{MLVU}~\cite{zhou2025mlvu} is a multi-task benchmark for long-video understanding.
Its videos range from about 3 minutes to over 2 hours, and its tasks cover
multimodal and long-context reasoning, including plot analysis and multi-event
retrieval.
\end{itemize}

\subsection{Baseline Details and Fair Adaptation}

All methods share the same backbone, identical sampled video prefixes up to each
query timestamp, total final visual token budget, and ReKV retrieval setting within
each comparison. For offline-oriented baselines that operate on four-frame windows,
any incomplete trailing window at query time uses only the frames already received
without waiting for future frames. Methods with adaptive allocation may retain
different numbers of tokens across frames, but their total budget is matched. Our
streaming evaluations use ReKV as the common offline-to-streaming framework and
integrate each compression method into the same processing pipeline.

\paragraph{Offline-to-streaming framework.}
\begin{itemize}
\item \textbf{ReKV}~\cite{di2025rekv} is a training-free framework that adapts
existing offline Video-LLMs to streaming video question answering. In our setup,
sliding-window attention, CPU KV offloading, and query-dependent retrieval are all
enabled. The local attention window holds 15,000 tokens (excluding the initial
prompt), and the offloaded video KV caches are retrieved per query and reloaded into
GPU memory: each layer retrieves up to 64 blocks on LLaVA-OneVision (1 sampled frame
per block) or 32 blocks on Qwen3-VL (2 sampled frames per block). We include
uncompressed ReKV as the reference and use the identical retrieval configuration for
all token compression methods.
\end{itemize}

\paragraph{Streaming-compatible compression methods.}
\begin{itemize}
\item \textbf{ToMe}~\cite{bolya2023tome} merges similar tokens inside the vision
transformer. We apply it independently to each incoming frame, so its decision uses
the current-frame representation and does not access future frames.

\item \textbf{VisionZip}~\cite{yang2025visionzip} selects informative visual
tokens after the vision encoder. We apply it independently to each incoming frame,
so it shortens the downstream multimodal sequence without accessing future frames,
but does not reduce the ViT computation already incurred for the discarded tokens.

\item \textbf{STC}~\cite{wang2025stc} is a hierarchical streaming framework with
two components. STC-Cacher reduces ViT encoding by caching and reusing features from
temporally similar frames, while STC-Pruner compresses the visual-token sequence
before the LLM according to spatial and temporal relevance.
\end{itemize}

\paragraph{Offline-oriented compression methods.}
During incremental evaluation, these methods jointly process a shared four-frame
window, following the protocol in the main paper.
\begin{itemize}
\item \textbf{VidCom$^2$}~\cite{liu2025vidcom2} adjusts frame-level compression
according to frame uniqueness.

\item \textbf{UniComp}~\cite{yuan2025unicomp} uses informational uniqueness for
semantic frame grouping, adaptive token allocation, and fine-grained spatial
compression.

\item \textbf{EarlyTom}~\cite{wang2026earlytom} adaptively segments a video based on similarity between adjacent frames, merges redundant frames within selected vision encoder layers, and performs decoupled spatial token selection after encoding. Its merging decisions require joint access to neighboring frames.
\end{itemize}

In contrast, \methodname{} causally prunes visual tokens down to a candidate set inside selected
ViT layers and applies spatial-aware weighted pooling after the projector. It
therefore reduces computation in the visual encoder while preserving the same final
token budget.

\section{Robustness Across Sampling Rates and Retrieval Budgets}
\label{sec:robustness}

\begin{table}[!t]
\centering
\setlength{\tabcolsep}{4pt}
\small
\begin{tabular}{@{}cl|rrr|r@{}}
\toprule
\textbf{FPS} & \textbf{Method} & \textbf{Back.} & \textbf{Real.} & \textbf{Forw.} & \textbf{Overall} \\
\midrule
\multirow{3}{*}{0.5}
& STC & \underline{44.3} & 55.3 & 45.7 & \underline{48.4} \\
& UniComp & 40.3 & \underline{55.5} & \underline{46.9} & 47.6 \\
& \textbf{\methodname{}} & \textbf{45.3} & \textbf{58.6} & \textbf{48.6} & \textbf{50.9} \\
\midrule
\multirow{3}{*}{1.0}
& STC & \underline{44.6} & \underline{58.0} & \underline{44.9} & \underline{49.2} \\
& UniComp & 41.9 & 57.7 & 44.2 & 47.9 \\
& \textbf{\methodname{}} & \textbf{46.4} & \textbf{60.2} & \textbf{48.5} & \textbf{51.7} \\
\midrule
\multirow{3}{*}{2.0}
& STC & \underline{46.1} & 56.9 & \underline{43.9} & \underline{49.0} \\
& UniComp & 42.5 & \underline{58.0} & 43.7 & 48.1 \\
& \textbf{\methodname{}} & \textbf{47.0} & \textbf{58.4} & \textbf{46.2} & \textbf{50.5} \\
\bottomrule
\end{tabular}
\caption{OVO-Bench category and Overall scores (\%) across input sampling
rates with the default retrieval budget of 64. Back./Real./Forw. denote Backward Tracing, Real-Time Visual
Perception, and Forward Active Responding. Best results are bold and second-best
results are underlined.}
\label{tab:ovo-fps-robustness}
\end{table}

\noindent\textbf{Robustness to the Sampling Rate.}~
A streaming method should not depend on a particular sampling rate, because
deployed systems sample frames at different rates depending on latency and
compute constraints. Table~\ref{tab:ovo-fps-robustness} therefore varies the
input sampling rate while fixing the retrieval budget and the
final token budget. \methodname{} consistently outperforms both baselines
across the evaluated sampling rates.
This robustness is consistent with the design of \methodname{}. Temporal
novelty is computed against tokens retained from the most recent frames rather
than against raw frame content, so a higher sampling rate mainly introduces
temporally redundant observations that the causal scoring is designed to discard.
Increasing the sampling rate yields diminishing returns rather than consistent
improvements across methods. STC and \methodname{} fluctuate beyond a moderate
rate, while UniComp improves only marginally. Additional frames can contribute
little new evidence while competing for the same retrieval budget, so denser
sampling is not a substitute for better token selection.

\begin{table}[!t]
\centering
\setlength{\tabcolsep}{4pt}
\small
\begin{tabular}{@{}cl|rrr|r@{}}
\toprule
\textbf{$\boldsymbol{K}$} & \textbf{Method} & \textbf{Back.} & \textbf{Real.} & \textbf{Forw.} & \textbf{Overall} \\
\midrule
\multirow{3}{*}{32}
& STC & \underline{43.2} & \underline{54.6} & 42.9 & \underline{46.9} \\
& UniComp & 41.4 & 53.8 & \underline{43.3} & 46.1 \\
& \textbf{\methodname{}} & \textbf{44.4} & \textbf{56.3} & \textbf{45.8} & \textbf{48.8} \\
\midrule
\multirow{3}{*}{64}
& STC & \underline{44.3} & 55.3 & 45.7 & \underline{48.4} \\
& UniComp & 40.3 & \underline{55.5} & \underline{46.9} & 47.6 \\
& \textbf{\methodname{}} & \textbf{45.3} & \textbf{58.6} & \textbf{48.6} & \textbf{50.9} \\
\midrule
\multirow{3}{*}{128}
& STC & \underline{44.3} & \underline{57.5} & 48.1 & \underline{50.0} \\
& UniComp & 40.0 & 57.2 & \underline{49.7} & 49.0 \\
& \textbf{\methodname{}} & \textbf{46.1} & \textbf{59.8} & \textbf{51.4} & \textbf{52.4} \\
\bottomrule
\end{tabular}
\caption{OVO-Bench category and Overall scores (\%) across ReKV retrieval
budgets at 0.5 FPS. Abbreviations and emphasis follow
Table~\ref{tab:ovo-fps-robustness}.}
\label{tab:ovo-retrieval-robustness}
\end{table}

\noindent\textbf{Robustness to the Retrieval Budget.}~
ReKV answers a query by retrieving the $K$ most relevant frame-level KV caches,
so $K$ controls how much compressed history the LLM can access during answer
generation. Table~\ref{tab:ovo-retrieval-robustness} varies $K$ at the default
sampling rate of 0.5 FPS. The
Overall score of all three methods increases monotonically with $K$, as a
larger budget recovers more query-relevant context, and \methodname{} remains
best in every category at every budget. The gains are most apparent in the
Real-Time and Forward categories, which require recognizing evidence around
or after the query time, evidence that a larger retrieved set is more likely to include.
The stable margins across budgets suggest that the advantage of \methodname{}
comes from preserving better evidence during ingestion rather than from
exploiting a particular retrieval configuration. Since a larger $K$ also
increases KV access, attention cost, and memory during answer generation, the
retrieval budget can be adjusted to deployment constraints without retuning the
compression method.

\section{Additional Method Ablations}
\label{sec:ablations}
\begin{table}[!t]
\centering
\setlength{\tabcolsep}{5pt}
\small
\begin{tabular}{@{}l|rrr|r@{}}
\toprule
\textbf{Location} & \textbf{Back.} & \textbf{Real.} & \textbf{Forw.} & \textbf{Overall} \\
\midrule
Post-attention$^\dagger$ & \textbf{45.3} & 58.6 & 48.6 & 50.9 \\
Post-layer & 44.9 & \textbf{58.7} & \textbf{49.2} & \textbf{50.9} \\
\bottomrule
\end{tabular}
\caption{OVO-Bench category and Overall scores (\%) for the location of token
removal inside the ViT. The bold values denote the best results, and $\dagger$
marks \methodname{}'s default configuration.}
\label{tab:pruning-location}
\end{table}

\noindent\textbf{Location of ViT Pruning.}~
Both variants in Table~\ref{tab:pruning-location} compute temporal novelty from
the key representations produced by the current self-attention layer and differ
only in when low-scoring tokens are removed. The two placements produce nearly
identical Overall scores. We retain post-attention removal,
which also avoids the current layer's MLP computation for discarded tokens.

\begin{figure*}[!t]
\centering
\begin{minipage}[t]{0.47\textwidth}
  \centering
  \includegraphics[width=0.95\linewidth]{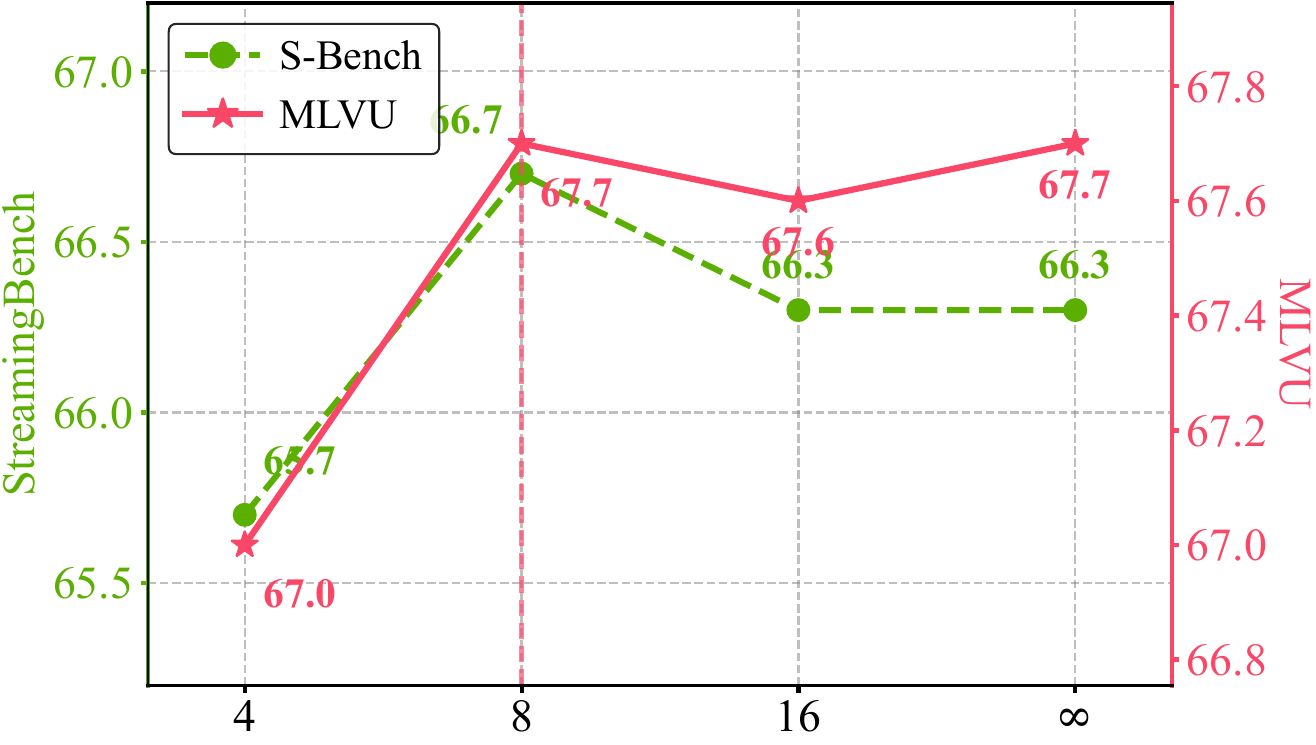}
  \captionof{figure}{Sensitivity to the reference-frame interval. A moderate
  interval performs best on StreamingBench and remains consistent on MLVU.}
  \label{fig:reference-interval}
\end{minipage}
\hfill
\begin{minipage}[t]{0.47\textwidth}
  \centering
  \includegraphics[width=0.95\linewidth]{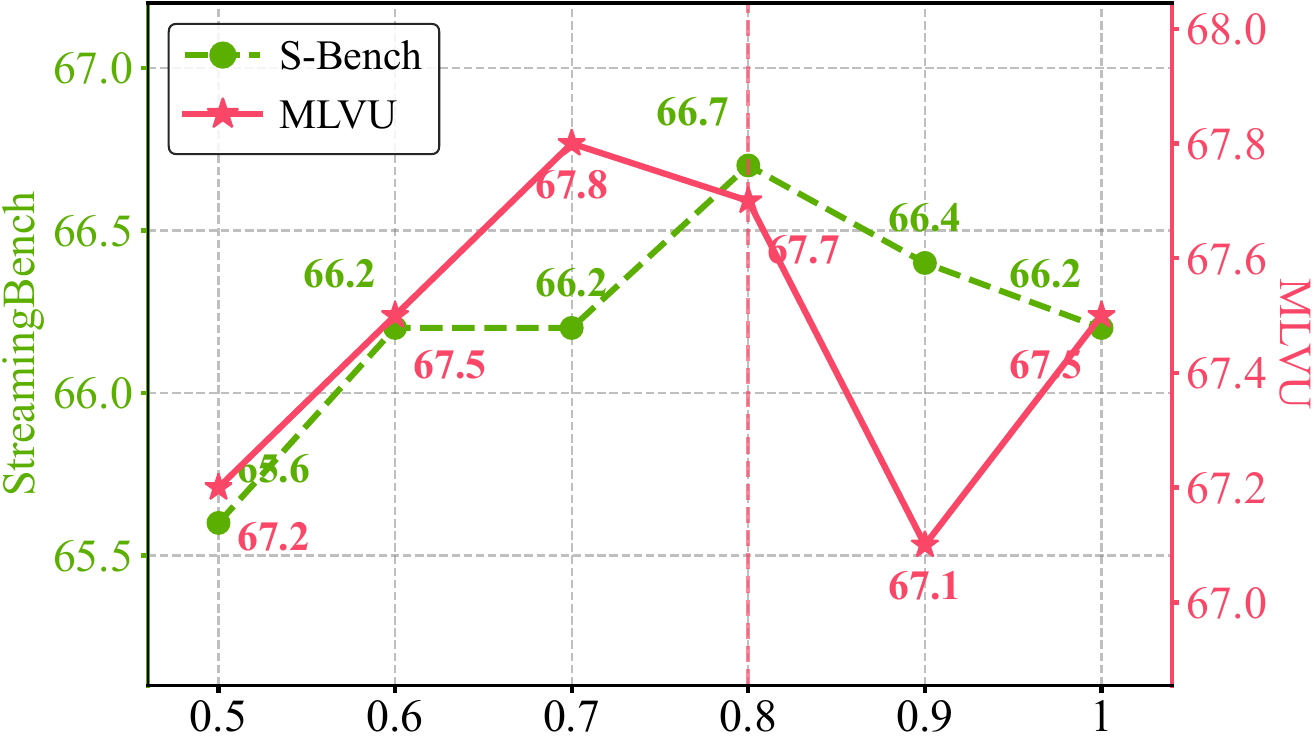}
  \captionof{figure}{Sensitivity to the score smoothing coefficient $\eta$.
  Mild smoothing performs best on StreamingBench and transfers well to MLVU.}
  \label{fig:score-history}
\end{minipage}
\end{figure*}

\noindent\textbf{Reference-Frame Interval.}~
The reference-frame interval controls how often \methodname{} resets the
history bank with a new reference frame to re-anchor the temporal comparison.
Figure~\ref{fig:reference-interval} shows that a moderate interval performs
best on StreamingBench and remains consistent on MLVU.
Shorter intervals score more frames as references, so fewer frames benefit
from novelty comparison against recently retained history. Longer intervals
permit more chained comparisons through retained tokens between resets, which
can accumulate drift.

\noindent\textbf{Score Smoothing Coefficient.}~
\methodname{} smooths token scores across pruning layers with an exponential
moving average controlled by $\eta$. Setting $\eta=1$ disables smoothing, so
selection relies only on the current layer's score. Smaller values preserve
more of the accumulated score for tokens that remain active.
Figure~\ref{fig:score-history} shows that mild smoothing is consistently
preferable, while performance degrades toward both extremes. The setting
$\eta=0.8$ performs best on StreamingBench (and remains consistent on MLVU) and is used by
default.

\section{Additional Qwen3-VL Comparisons}
\label{sec:qwen-additional}

\begin{table}[!t]
\centering
\setlength{\tabcolsep}{4pt}
\small
\begin{tabular}{@{}lcc@{}}
\toprule
\textbf{Method} & \textbf{OVO-Bench (\%) $\uparrow$} & \textbf{ViT (ms) $\downarrow$} \\
\midrule
VisionZip & 48.4 & 33.1 \\
ToMe & 46.3 & \textbf{24.1} \\
EarlyTom & \underline{48.5} & 28.5 \\
Full STC (w/ reuse) & 46.1 & 27.7 \\
\textbf{\methodname{}} & \textbf{49.2} & \underline{27.1} \\
\bottomrule
\end{tabular}
\caption{Additional baseline comparison on Qwen3-VL-8B-Instruct for OVO-Bench
at 20\% retention under matched budgets, along with per-chunk ViT latency.}
\label{tab:qwen-ovo-additional}
\end{table}

Whereas the main Qwen3-VL table evaluates the post-encoder pruner variant
(STC-Pruner), Table~\ref{tab:qwen-ovo-additional} supplements it with
VisionZip, ToMe, EarlyTom, and full STC (including feature reuse) on
OVO-Bench at 20\% retention under matched budgets. \methodname{} achieves the
highest accuracy (49.2\%) while reducing ViT latency by 18.1\% relative to the
full ViT (and 20.7\% at 10\% retention).

\section{Spatial Slot Partitioning}
\label{sec:slot-partition}

\begin{figure}[!t]
\centering
\includegraphics[width=0.95\columnwidth]{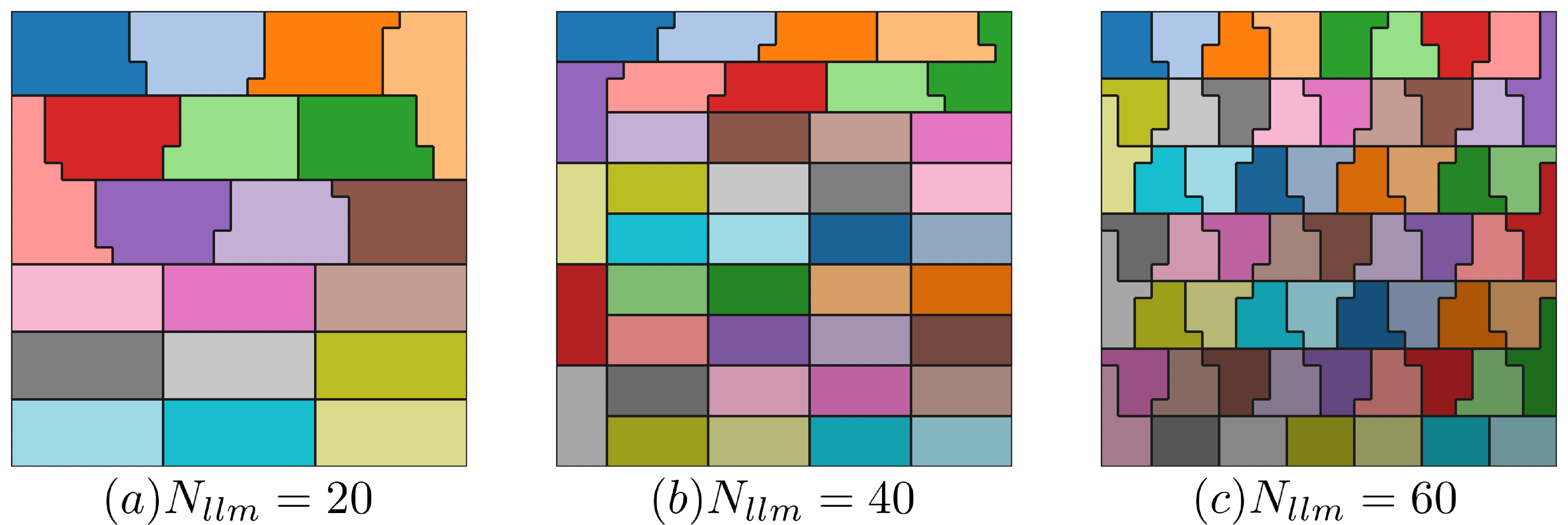}
\caption{Visualization of deterministic spatial slot partitions for three
output token budgets. Each color denotes one connected slot.}
\label{fig:slot-partitions}
\end{figure}

Spatial-aware pooling requires a deterministic partition of the original
patch grid into $N_{\mathrm{llm}}$ connected slots. We construct a path that
visits every patch exactly once by traversing narrow grid bands in alternating
directions. The path is then divided into $N_{\mathrm{llm}}$ consecutive
segments, with each segment defining one slot. Adjacent elements along the path
are also adjacent on the grid, so every slot remains connected under
four-neighbor adjacency. Dividing the path as evenly as possible gives each
slot either $\lfloor P/N_{\mathrm{llm}}\rfloor$ or
$\lceil P/N_{\mathrm{llm}}\rceil$ patches, where $P$ is the number of patches
in the grid.

The number and orientation of the bands are selected deterministically to
favor compact slot shapes. The resulting partition depends only on the grid
resolution and output budget, so it can be precomputed and reused for all
frames. Figure~\ref{fig:slot-partitions} illustrates the construction on the
$27\times27$ patch grid for three output budgets. Each color represents one
slot, and the partitions show that spatial coverage becomes progressively
finer as the output budget increases.

\section{Fused Temporal Novelty Computation}
\label{sec:fused-kernel}
On non-reference frames, SVP measures the temporal novelty of each active
token against the corresponding history bank of normalized representations of
recently retained tokens. Let
$k_{h,i}\in\mathbb{R}^{d}$ be the key of candidate $i$ at attention head $h$.
The head-averaged representation is
\begin{equation}
\phi_i=\frac{1}{H}\sum_{h=1}^{H}k_{h,i},
\end{equation}
and the temporal similarity and novelty scores are
\begin{equation}
r_i=\max_j\frac{\phi_i^\top\widehat{b}_j}
{\sqrt{\|\phi_i\|_2^2+\epsilon}},
\qquad u_i=1-r_i,
\end{equation}
where $\widehat{b}_j$ is a normalized vector in the retained history and
$\epsilon$ is a small constant for numerical stability.
Since $r_i$ is an $\epsilon$-stabilized cosine similarity, the temporal novelty
score $u_i$ lies in $[0,2]$.

The PyTorch implementation performs candidate normalization, similarity
computation, and maximum reduction as separate operators. Our Triton kernel
combines these operations and scans the retained history while maintaining an
FP32 running maximum for each candidate. This avoids materializing the full
similarity matrix. Averaging across attention heads remains outside the kernel.
For $C$ candidates, $M$ retained tokens, and feature dimension $d$, the fused
implementation preserves the $O(CMd)$ arithmetic complexity and reduces
auxiliary storage from $O(CM)$ to $O(C)$.

\begin{table}[!t]
\centering
\setlength{\tabcolsep}{12pt}
\small
\begin{tabular}{@{}lr@{}}
\toprule
\textbf{Implementation} & \textbf{Median ($\mu$s)} \\
\midrule
PyTorch & 833 \\
Fused Triton & \textbf{653} \\
\bottomrule
\end{tabular}
\caption{Latency of temporal novelty computation, including head averaging,
measured on the NVIDIA GeForce RTX 5090 GPU.}
\label{tab:fused-kernel-latency}
\end{table}

Table~\ref{tab:fused-kernel-latency} compares fused and unfused implementations
of the same mean-key temporal novelty computation. Fusion reduces latency by
21.6\% relative to the PyTorch implementation of the same mean-key path,
without altering the pruning rule. Compared with direct similarity computation
in the full 1152-dimensional key space, fused mean-key matching is about
11.2\% faster.

\section{Visualizations}
\label{sec:visualizations}

\begin{figure*}[!p]
\centering
\includegraphics[width=0.98\textwidth,height=0.465\textheight]{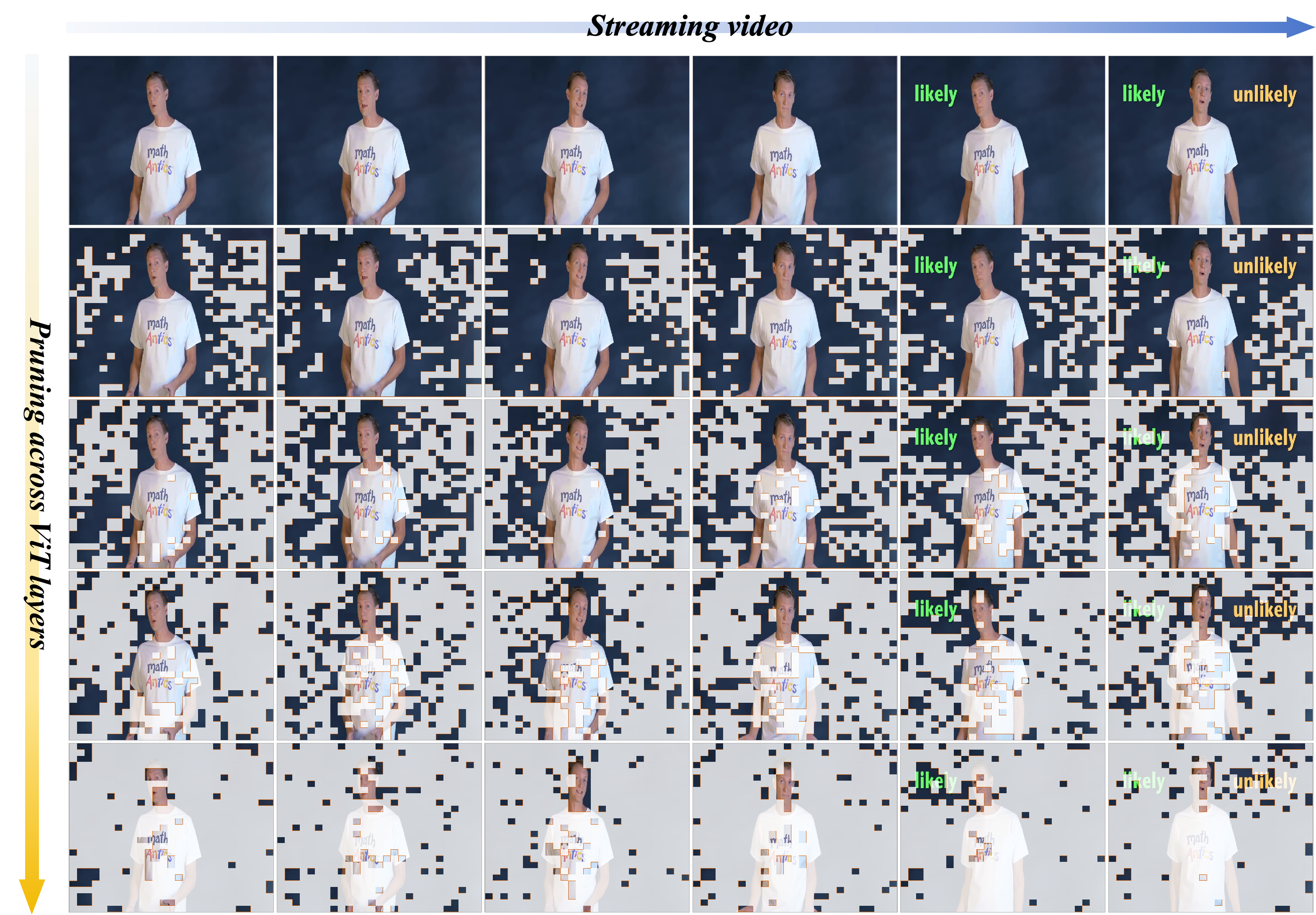}
\vspace{0.4em}

\includegraphics[width=0.98\textwidth,height=0.465\textheight]{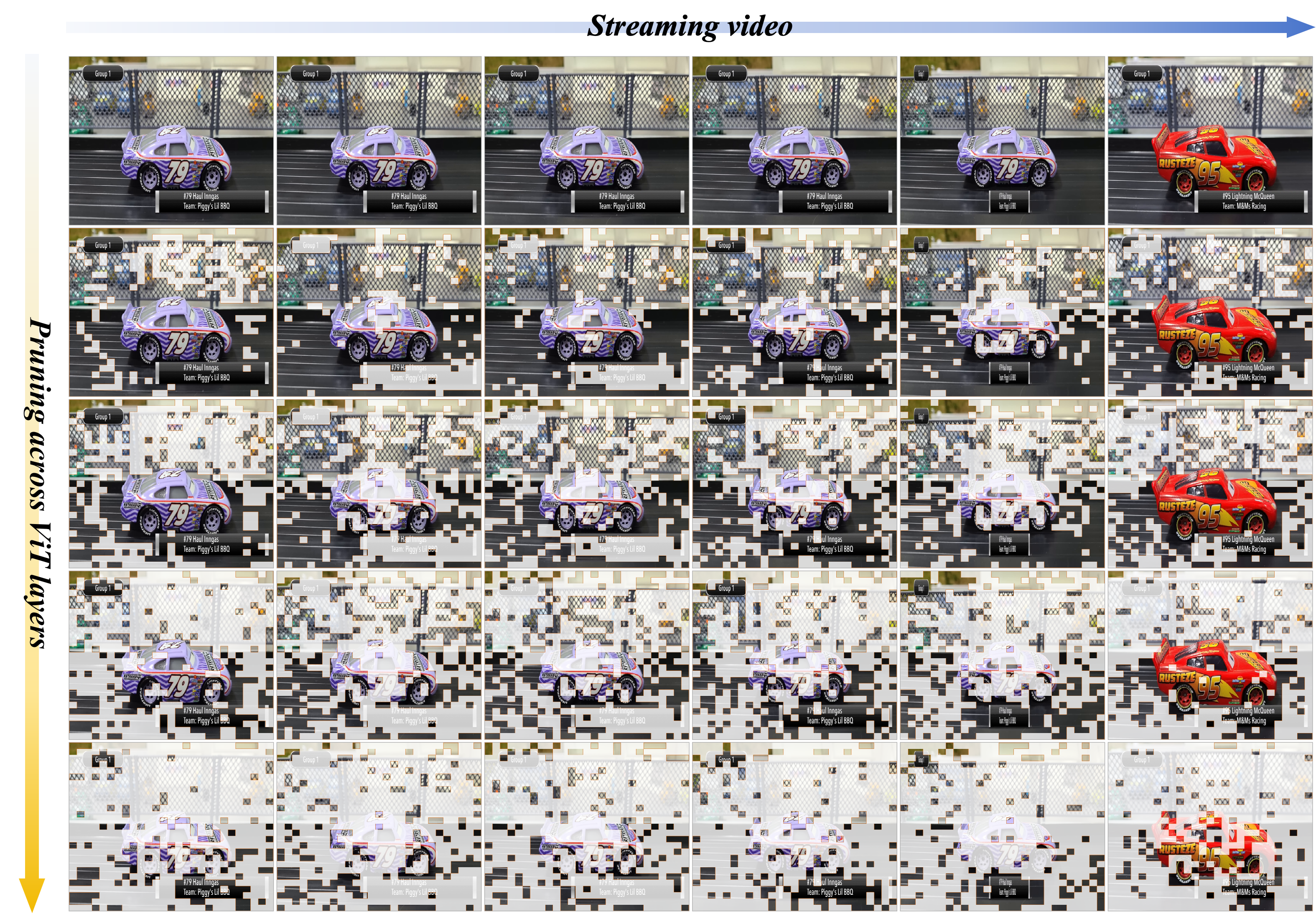}
\caption{Progressive token pruning on two streaming videos. The top row of
each panel shows the original frames, while subsequent rows visualize
retained token maps after successive pruning layers.}
\label{fig:visualization-a}
\end{figure*}

\begin{figure*}[!p]
\centering
\includegraphics[width=0.98\textwidth,height=0.465\textheight]{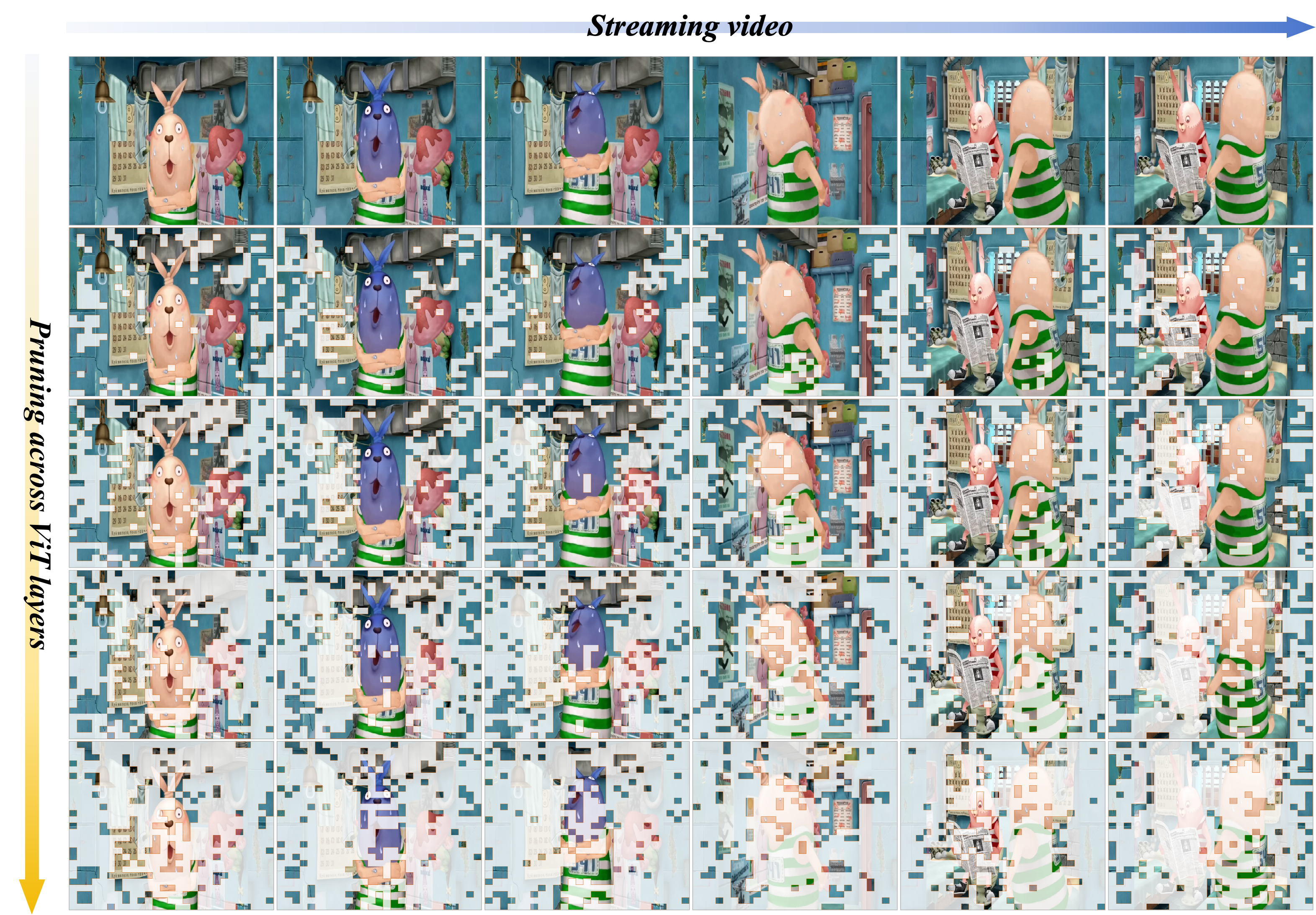}
\vspace{0.4em}

\includegraphics[width=0.98\textwidth,height=0.465\textheight]{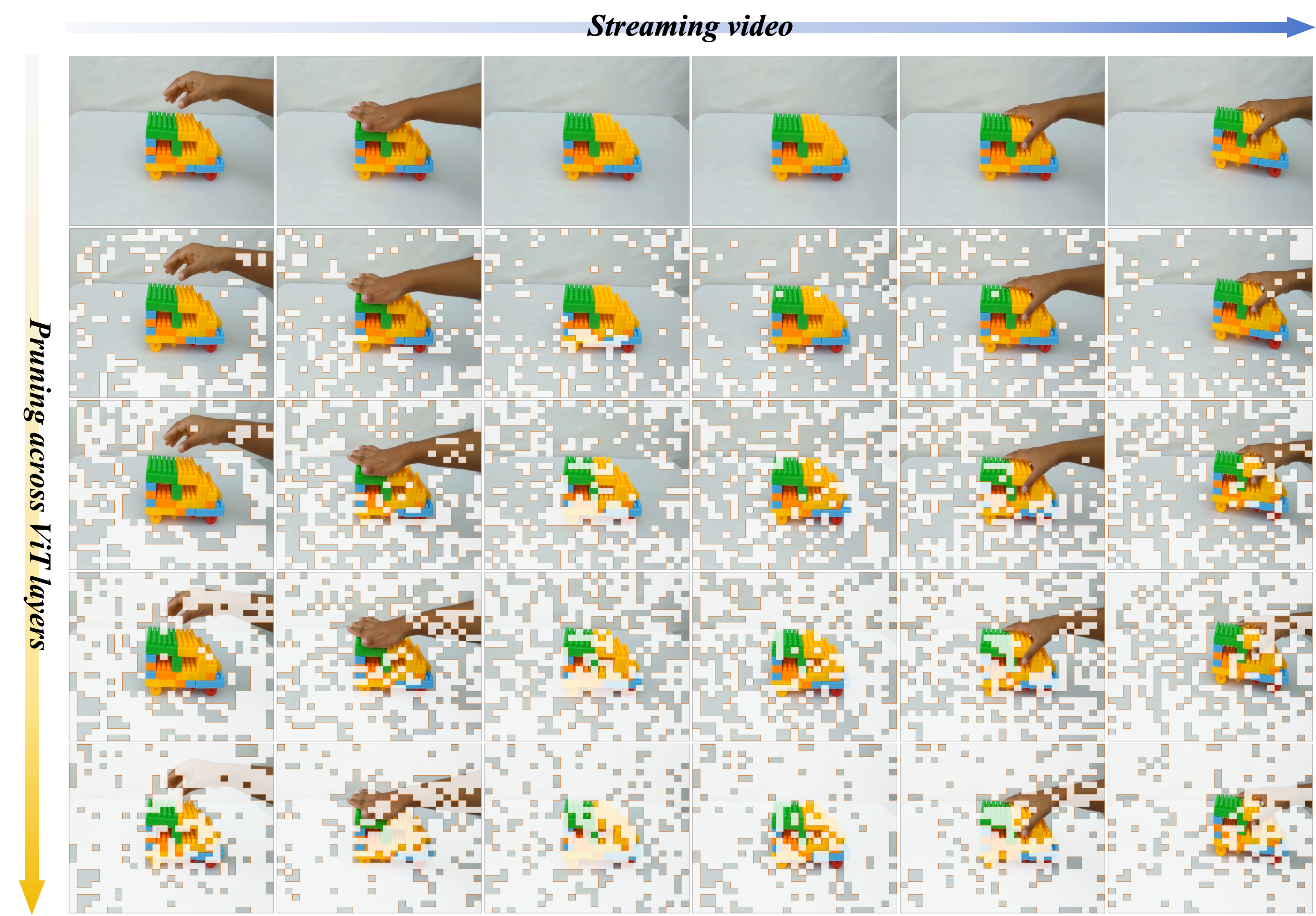}
\caption{Progressive token pruning on two additional streaming videos,
following the layout of Figure~\ref{fig:visualization-a}.}
\label{fig:visualization-b}
\end{figure*}

Figures~\ref{fig:visualization-a} and \ref{fig:visualization-b} visualize
progressive token pruning on four streaming
videos. Columns follow each video in temporal order. The top row shows the
original frames, and subsequent rows show the retained-token maps at successive
pruning layers. Masked patches denote removed tokens. The examples show how
\methodname{} progressively refines the retained-token set within the ViT while
consistently preserving informative visual tokens throughout the video stream.

\end{document}